%% file: main.tex
\PassOptionsToPackage{normalem}{ulem}
\PassOptionsToPackage{table}{xcolor}
\documentclass[10pt,letterpaper]{style}
\usepackage{amsmath,amssymb,tabularx,array,longtable,adjustbox,wrapfig,needspace,fix-cm}

\usepackage[scaled=0.88]{helvet}
\newif\ifoptimisticfont
\IfFileExists{assets/optimistic.tfm}{\IfFileExists{assets/Optimistic.ttf}{\optimisticfonttrue}{}}{}
\ifoptimisticfont
  \DeclareFontFamily{T1}{optimistic}{}
  \DeclareFontShape{T1}{optimistic}{m}{n}{<-> s * [0.88] assets/optimistic}{}
  \DeclareFontShape{T1}{optimistic}{b}{n}{<-> s * [0.88] assets/optimistic}{}
  \DeclareFontShape{T1}{optimistic}{bx}{n}{<-> ssub * optimistic/b/n}{}
  \pdfmapline{+optimistic < assets/Optimistic.ttf <T1-WGL4.enc}
  
\else
  \usepackage[scale=0.88]{tgheros}
  \PackageInfo{emcop}{Local Optimistic font files not found; using TeX Gyre Heros}
\fi
\DeclareTextFontCommand{\textbf}{\bfseries\sffamily}
\titleformat*{\paragraph}{\normalfont\sffamily\bfseries\upshape}

\renewcommand{\titlefont}{\huge}
\makeatletter
\renewcommand{\@toptitlebar}{}
\renewcommand{\@bottomtitlebar}{}
\makeatother
\renewcommand{\affiliationfont}{\normalsize}
\renewcommand{\sectionfont}{\fontsize{14.77}{10}\selectfont}
\renewcommand{\subsectionfont}{\fontsize{12.5}{10}\selectfont}

\input{paper_results}
\input{rule_results}

\newcommand{\methodname}{EMCoP}
\newcommand{\rlname}{\methodname-RL}
\newcolumntype{Y}{>{\raggedright\arraybackslash}X}
\newcommand{\paperrow}[1]{\csname #1Row\endcsname}

\setcitestyle{numbers,square,comma}
\hypersetup{pdftitle={EMCoP: Efficient Multi-Task Cooperative Perception},pdfauthor={Advait Gupta, Hasin Us Sami, Basak Guler, Hang Qiu, Srikanth Krishnamurthy, Amit Roy-Chowdhury}}
\title{\methodname: Efficient Multi-Task \mbox{Cooperative Perception}}
\renewcommand{\authorlist}{{\normalsize\sffamily\bfseries Advait Gupta, Hasin Us Sami, Basak Guler, Hang Qiu, Srikanth Krishnamurthy, Amit Roy-Chowdhury}}
\affiliation{\textrm{University of California, Riverside}}
\checkdata[Website]{\url{https://ucr-vision-and-learning-group.github.io/EMCoP}}
\checkdata[Contact]{\email{advait.gupta@email.ucr.edu}}
\abstract{\input{sec/0_abstract}}

\begin{document}
\maketitle
\thispagestyle{plain}
\input{sec/1_intro}
\input{sections/related_work}
\input{sections/methods_revision}
\input{sections/experiments_revision}
\input{sections/conclusion}
\label{end:main}
{\small
\bibliographystyle{ieeenat_fullname}
\bibliography{main}
}
\clearpage
\appendix
\input{sections/appendix_revision}
\input{sections/statements}
\end{document}

%% file: paper_results.tex
\newcommand{\LocalADE}{0.7047}
\newcommand{\FullADE}{0.6039}
\newcommand{\LocalCol}{11.41}
\newcommand{\FullCol}{6.47}
\newcommand{\HighADE}{0.6109}
\newcommand{\HighGain}{93.12}
\newcommand{\HighVol}{32.88}
\newcommand{\HighCol}{8.59}

\newcommand{\WFortyADE}{0.6179}
\newcommand{\WFortyGain}{86.13}
\newcommand{\WFortyVol}{49.84}
\newcommand{\WFortyCol}{9.18}
\newcommand{\WFortyRow}{\WFortyVol & \WFortyGain & \WFortyADE & \WFortyCol}
\newcommand{\CooperADE}{0.6116}
\newcommand{\CooperGain}{92.39}
\newcommand{\CooperVol}{86.83}
\newcommand{\CooperCol}{7.88}

\newcommand{\DetADE}{0.6883}
\newcommand{\DetGain}{16.30}
\newcommand{\DetVol}{33.30}
\newcommand{\DetCol}{11.06}
\newcommand{\DetRow}{\DetVol & \DetGain & \DetADE & \DetCol}
\newcommand{\SegADE}{0.6658}
\newcommand{\SegGain}{38.63}
\newcommand{\SegVol}{66.60}
\newcommand{\SegCol}{11.06}
\newcommand{\SegRow}{\SegVol & \SegGain & \SegADE & \SegCol}
\newcommand{\MotADE}{0.7111}
\newcommand{\MotGain}{-6.37}
\newcommand{\MotVol}{0.09}
\newcommand{\MotCol}{11.06}

\newcommand{\DetSegADE}{0.6661}
\newcommand{\DetSegGain}{38.34}
\newcommand{\DetSegVol}{99.89}
\newcommand{\DetSegCol}{8.59}

\newcommand{\DetMotADE}{0.6707}
\newcommand{\DetMotGain}{33.75}
\newcommand{\DetMotVol}{33.40}
\newcommand{\DetMotCol}{10.59}
\newcommand{\DetMotRow}{\DetMotVol & \DetMotGain & \DetMotADE & \DetMotCol}
\newcommand{\SegMotADE}{0.6619}
\newcommand{\SegMotGain}{42.43}
\newcommand{\SegMotVol}{66.68}
\newcommand{\SegMotCol}{10.59}
\newcommand{\SegMotRow}{\SegMotVol & \SegMotGain & \SegMotADE & \SegMotCol}
\newcommand{\AllTasksADE}{0.6039}
\newcommand{\AllTasksGain}{100.00}
\newcommand{\AllTasksVol}{100.00}
\newcommand{\AllTasksCol}{6.47}

\newcommand{\WhenADE}{0.6372}
\newcommand{\WhenGain}{67.00}
\newcommand{\WhenVol}{56.42}
\newcommand{\WhenCol}{11.18}
\newcommand{\WhenRow}{\WhenVol & \WhenGain & \WhenADE & \WhenCol}
\newcommand{\WhoADE}{0.6662}
\newcommand{\WhoGain}{38.19}
\newcommand{\WhoVol}{31.76}
\newcommand{\WhoCol}{10.12}
\newcommand{\WhoRow}{\WhoVol & \WhoGain & \WhoADE & \WhoCol}
\newcommand{\IndependentADE}{0.6753}
\newcommand{\IndependentGain}{29.17}
\newcommand{\IndependentVol}{33.47}
\newcommand{\IndependentCol}{11.06}
\newcommand{\IndependentRow}{\IndependentVol & \IndependentGain & \IndependentADE & \IndependentCol}

%% file: rule_results.tex
\newcommand{\RuleHighVol}{26.61}
\newcommand{\RuleHighGain}{92.44}
\newcommand{\RuleHighADE}{0.6116}
\newcommand{\RuleHighCol}{8.35}

%% file: sec/0_abstract.tex
Cooperative perception helps connected agents understand their surroundings by exchanging information from different viewpoints. Existing cooperative perception methods often optimize sharing for individual perception tasks. However, agents need to run multiple tasks simultaneously to support safety-critical decisions such as path planning and obstacle avoidance. For instance, combining a surrounding object’s position, its expected movement and road layout helps an agent plan a feasible path. A naive extension of state-of-the-art frameworks would be to exchange information for all tasks independently, imposing heavy strain on shared bandwidth. However, tasks can provide overlapping information: e.g., detection and segmentation can both indicate that a region is occupied. If either provides enough information to plan around it, sharing additional features from both may improve their separate predictions without improving the path. Motivated by this insight, we introduce EMCoP, an \textbf{E}fficient \textbf{M}ulti-task \textbf{Co}operative \textbf{P}erception framework that trains a single reinforcement-learning policy to consider all tasks together when deciding how much information each task should share in the current scene. By evaluating the decision space through its effect on the agent's planned path, the policy learns which combinations keep path errors and collisions low while minimizing communication. EMCoP further reduces communication by identifying recurring situations where recently received information remains sufficient. We evaluate EMCoP in cooperative driving on V2X-Sim. Extensive experiments demonstrate that EMCoP is able to reduce communication volume by up to $73\%$ relative to full sharing, where every agent broadcasts all task information without selection.

%% file: sec/1_intro.tex
\section{Introduction}
\label{sec:introduction}

A robotic agent's sensors provide a limited view of its surroundings. Other agents may observe regions beyond that view, see objects hidden behind obstructions, or observe distant objects clearly. Cooperative perception brings these observations together through messages containing information derived from each agent's sensor inputs, such as features describing the surrounding scene~\citep{li2021disconet}. Sharing this information can improve perception, but transmitting all features from every agent requires substantial bandwidth. Selective communication therefore aims to preserve useful information while reducing volume of the exchanged data~\citep{hu2022where2comm}.

\begin{figure}[h]
  \centering
  \includegraphics[width=0.9\textwidth]{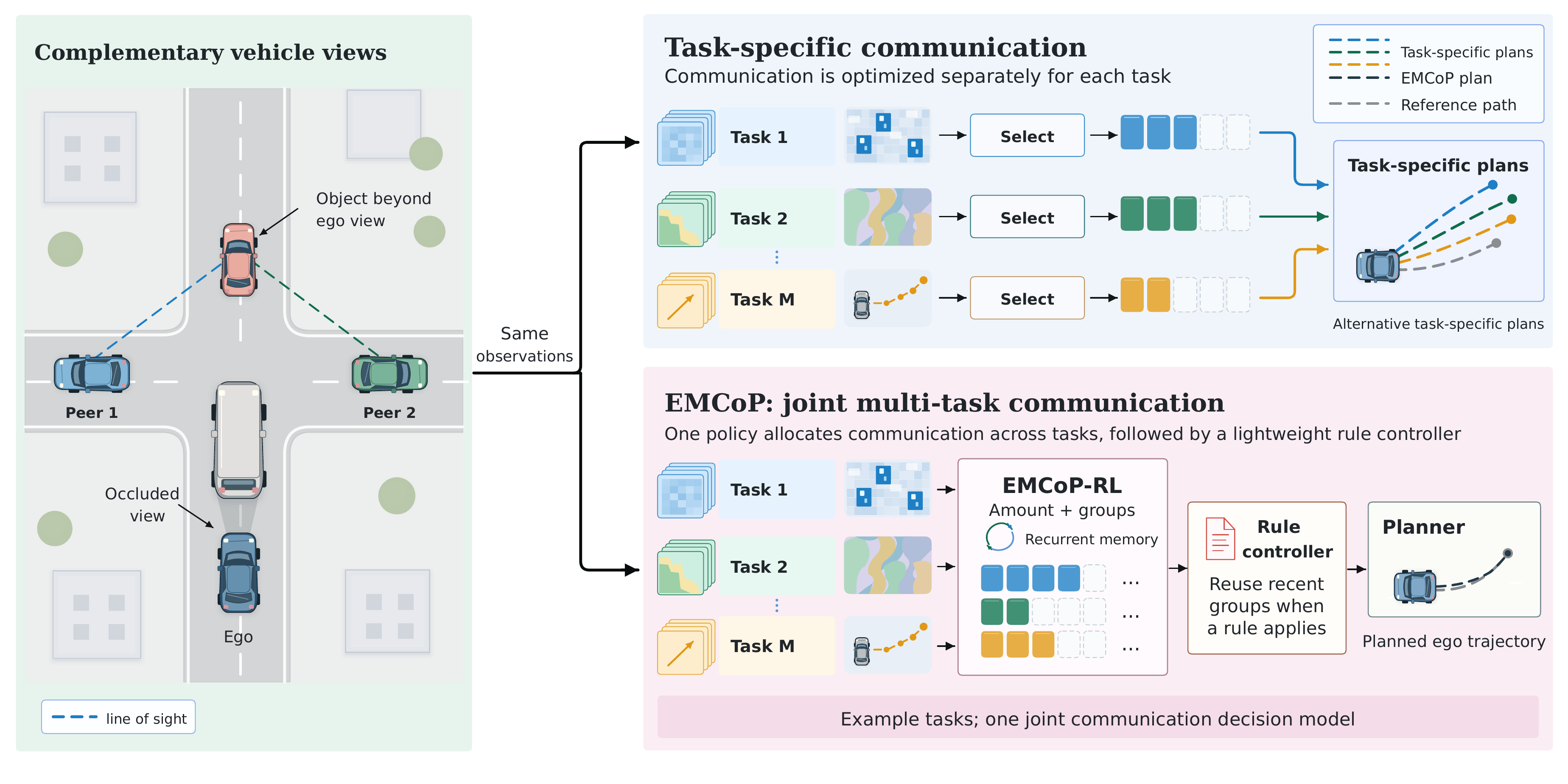}

  \caption{\textbf{Multi-task cooperative perception with \methodname{}.} \textbf{Left:} Peer vehicles observe information hidden from the ego vehicle. \textbf{Upper right:} Task-specific communication methods optimize sharing for individual task~\citep{liu2020who2com,liu2020when2com,hu2022where2comm,yang2023how2comm,coopertrim2026}. \textbf{Lower right:} \methodname{} jointly chooses what to share across multiple tasks, then uses rules to reuse recent messages. The combined information supports one accurate ego plan.}

  \label{fig:intro}
\end{figure}

Existing methods reduce communication by selecting spatial regions using confidence maps~\citep{hu2022where2comm}, selecting features and adapting the amount shared~\citep{coopertrim2026}, or learning which agents exchange information and when~\citep{liu2020when2com, liu2020who2com}. A key limitation of these approaches is that they optimize sharing for individual perception tasks to preserve task-specific accuracy (Figure~\ref{fig:intro}). However, for navigation, the practical value of shared information lies in how well it supports trajectory planning and obstacle avoidance~\citep{hu2023uniad,yu2024univ2x,liu2024codriving}. These decisions can require information from several tasks together. For example, detection locates another agent but cannot establish whether it will cross the planned path; motion prediction adds its expected movement and segmentation available space, together guiding a path that accounts for the other agent's movement, avoiding collisions.

Considering tasks together also creates opportunities to reduce communication. For example, detection and segmentation can both indicate a region is occupied. 
% If either provides enough information for the planner to avoid it, {\color{red}sending additional features for both may improve their separate predictions without improving the path.} \hasin{ Are we saying that sending redundant features may improve independent task performance? Then, it is a weakness to our contribution.}
If either task already tells the planner to avoid the region, sending same information from the other task costs extra bytes without changing the planned path. Optimizing sharing independently for each task does not account for this overlapping benefit. Moreover, different tasks can require different amounts of transmitted data. When their information offers similar planning benefits and sending both adds little value over sending just one, joint optimization can preserve planning quality by choosing information requiring fewer bytes. This raises the question: \emph{how much information should each task share, and which parts to send, to preserve trajectory planning quality with reduced communication?}

We introduce \methodname{}, an \textbf{E}fficient \textbf{M}ulti-task \textbf{Co}operative \textbf{P}erception framework that jointly learns how much information each agent shares for each task and which parts to send, balancing communication cost against the tasks’ combined contribution to trajectory planning. The value of a transmission depends on the current scene, confidence in task predictions, transmission cost, and information already available at receivers. 
% For example, as another agent approaches the planned path, movement updates may become more valuable than additional detail about unchanged surroundings. {\color{red}Keeping the same sharing allocation can spend communication on details that add little while missing an important update.} \hasin{ What do we mean by by "same sharing allocation". Why do we miss important update? Your earlier writing creates an idea that optimizing tasks independently may transmit redundant info, but nowhere it says about possibility of missing some updates.}
For example, when another vehicle approaches the planned path, sharing more information about its motion may help the planner more than sending another segmentation update about an unchanged road layout.

Sharing decisions also affect later plans because receivers retain the information they receive. What is sent now therefore changes what needs to be sent later. To learn these connected decisions, \methodname{} trains a single reinforcement-learning policy, \rlname{}, using current observations and recent sharing history. RL is well suited to this setting because it learns to balance competing objectives while accounting for how each decision affects later outcomes~\citep{leong2020deepreinforcementlearningwireless, Funk_2021}. The policy chooses how much information each agent shares for each task and which parts to send. We evaluate these decisions using a separately trained, frozen trajectory planner that combines the available local and shared task information to predict the agent’s future path. Feedback on trajectory error, predicted collisions, and transmitted bytes guides the policy toward sharing choices that minimize the number of bytes transmitted relative to broadcasting information from all tasks without selection, while preserving trajectory planning quality over time. We assess trajectory planning quality using average displacement error (ADE) and predicted collision rate, defined in Section~\ref{sec:experiments}.

% {\color{red}Our offline comparisons show that some updates selected by \rlname{} can be skipped with little change in trajectory quality when receivers already hold recent information.} \hasin{What doe we mean by updates here? Change in decision which features to share? We need to make it clear.}  
Our offline comparisons show that when every receiver already has a recent copy of a feature group selected by \rlname{}, skipping the update to that group has little effect on trajectory quality in some scenes. E.g., if the area along the planned path remains unchanged and no nearby agent is expected to enter it, another update may add no benefit. \methodname{} compares otherwise identical runs with and without selected updates, measuring communication savings and changes in trajectory quality. We derive rules from these comparisons, retaining those supported across additional training scenes to reduce communication with little change in trajectory quality. At runtime, a lightweight controller skips policy-selected updates only when a rule matches and every receiver has a sufficiently recent copy; otherwise, the policy’s selection remains unchanged.

We evaluate \methodname{} in cooperative driving on the official V2X-Sim test set with three tasks: detection, segmentation, and motion prediction~\citep{li2022v2xsim}.  We compare against four adapted baselines: Who2com, When2com, Where2comm, and CooperTrim. \textcolor{black}{We also compare joint and separate task policies under matched training settings.} We use two reference settings: \emph{local-only} uses only the planning agent's own observations, while \emph{all-on} combines these with complete task information broadcast by every peer without selection. We report ADE gain retained, the percentage of the reduction in trajectory error achieved by all-on over local-only that a method preserves. Local-only defines 0\% retained gain and all-on defines 100\%. \textcolor{black}{\methodname{} retains \RuleHighGain\% of this improvement using \RuleHighVol\% of the all-on task-message communication volume.}

Our main contributions can be summarized as:
\begin{itemize}
  \setlength{\itemsep}{0pt}

  \item \textbf{Joint multi-task RL.} A single policy jointly chooses each task's sharing rate \& content, balancing transmission costs against the tasks' combined effect on trajectory quality.
  \item \textbf{Rule-based update skipping.} Offline trials yield a lightweight controller that conditionally skips policy-selected updates, ensuring all receivers hold recent copies.

  \item \textbf{Planning-based evaluation.} \textcolor{black}{A frozen trajectory planner compares communication volume, ADE, and collision rates, with task-combination and matched joint-vs-independent ablations on the  test set.}
\end{itemize}

%% file: sections/related_work.tex
\section{Related Work}
\label{sec:related}
\vspace{-0.5em}
\textbf{Communication-efficient cooperative perception.} Existing methods improve fusion~\citep{chen2019fcooper,xu2022opv2v,xu2022v2xvit,xu2023cobevt}, learn communication partners and groups~\citep{liu2020who2com,liu2020when2com}, and distill collaboration graphs~\citep{li2021disconet}. Where2comm and CooperTrim selectively share spatial regions and features~\citep{hu2022where2comm,coopertrim2026}. Other work addresses delays~\citep{yang2023how2comm,lei2022syncnet}, compression~\citep{hu2024codefilling}, reconstruction~\citep{wang2023core}, and heterogeneous tasks~\citep{gao2025stamp}. These approaches leave joint allocation across separate task messages unresolved when planning benefits overlap and byte costs differ.

\textbf{Cooperative prediction and planning.} Prior systems connect cooperation to  prediction~\citep{wang2020v2vnet,wang2025cmp}, integrate perception and prediction for planning~\citep{chen2022lav,hu2023uniad}, and enable cooperative driving~\citep{cui2022coopernaut,yu2024univ2x}. CoDriving and Select2Drive further guide communication using driving  needs~\citep{liu2024codriving,huang2025select2drive}. However, integrating tasks for planning does not itself determine how much each task should send or what it adds beyond the others

\textbf{Learning decisions and reusing experience.} Policy optimization, adaptive penalties, and memory support sequential cost-quality decisions~\citep{schulman2017ppo,schulman2016gae,stooke2020pid,cho2014gru,hausknecht2015drqn}; ReSCo-SAC allocates resources across semantic tasks~\citep{zhang2026resco}. Experience reuse improves later action selection and execution through feedback and skills~\citep{shinn2023reflexion,wang2023voyager}; e.g., FaSTA$^*$ reduces planning computation by reusing previously successful tool sequences~\citep{gupta2026fasta}. These methods reuse experience to improve action selection, reducing computation in their respective domains; \methodname{} applies it to cooperative perception, skipping unnecessary updates to reduce transmission costs.

\methodname{} addresses overlapping planning benefits and unequal byte costs by jointly learning sharing amounts and groups across tasks using their combined planning outcomes. Paired trials yield rules that skip unnecessary updates when existing information remains sufficient for planning.

%% file: sections/methods_revision.tex
\section{\methodname{}: Design and Methodology}
\label{sec:method}

\begin{figure}[h]
 \centering
 \includegraphics[width=\linewidth]{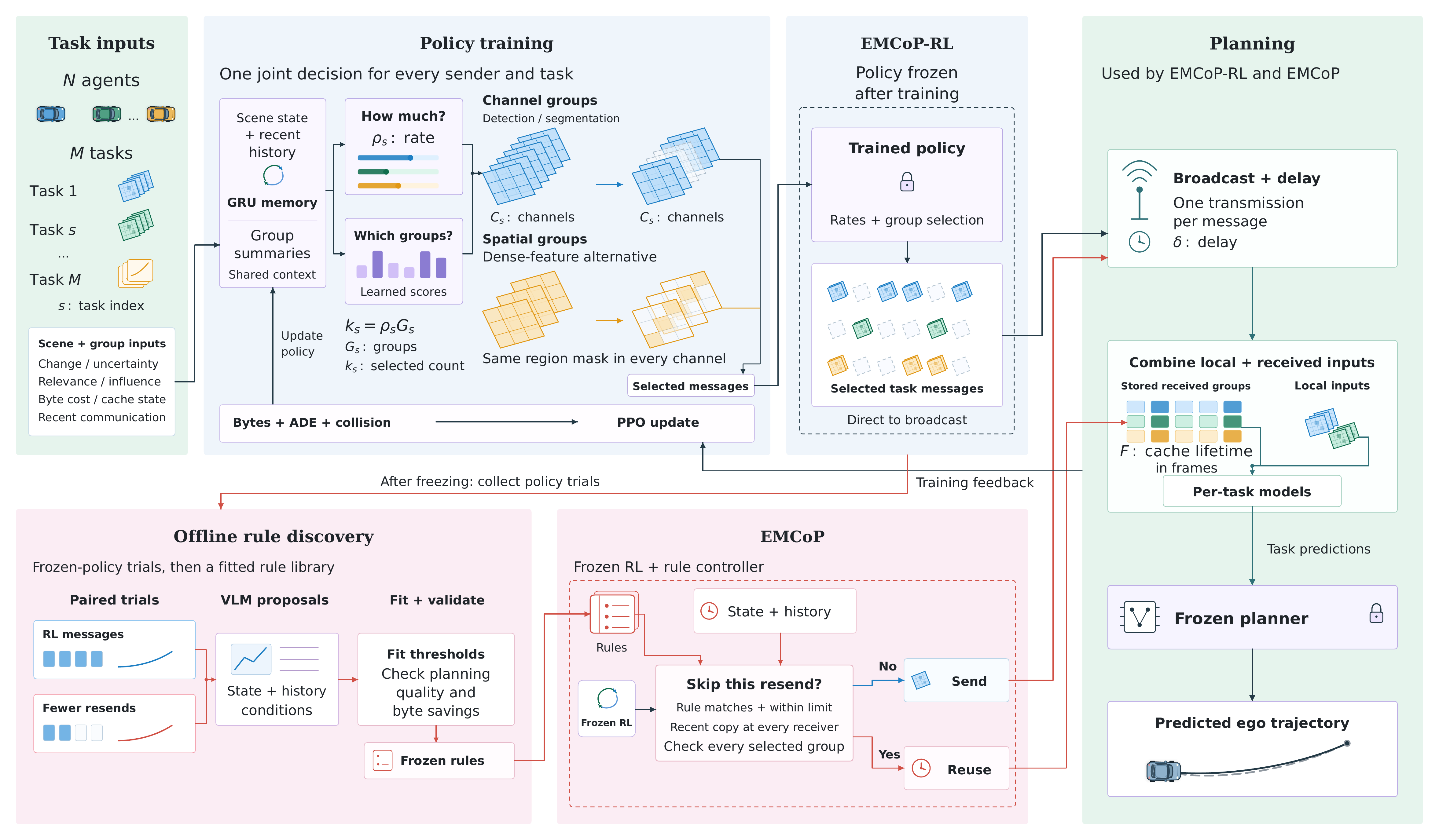}

 \caption{\textbf{\methodname{} framework.} \textbf{Top:} The policy jointly selects sharing amounts and groups, trained using serialized bytes and planning outcomes. Detection and segmentation use channel groups; motion uses complete histories grouped by region. \textbf{Bottom:} Paired omission trials support fitted rules that filter the frozen policy's selections. \textbf{Right:} Both variants use the same task-processing and fixed-planner stages. Dense messages use delayed delivery and receiver caches; motion uses history withholding and forecast reuse.}
 \label{fig:method}

\end{figure}

We address how agents can minimize communication volume across tasks, measured relative to broadcasting information from all tasks all-on, while preserving trajectory quality. In \methodname{}, we train a single RL policy, \rlname{}, to jointly choose how much information each agent shares for each task and which parts to send, based on their combined planning benefit and communication cost. We then derive rules from offline comparisons with and without selected updates, allowing a lightweight controller to skip policy-selected updates when recently received information remains sufficient. Figure~\ref{fig:method} illustrates the framework.

\subsection{Problem setup}
\label{sec:setup}

Given $N$ cooperating agents performing $M$ tasks, agent $i$ plans its trajectory using its own observations and information shared by peers $j\in\{1,\ldots,N\}\setminus\{i\}$. At frame $t$, each peer's information for task $s\in\{1,\ldots,M\}$ is partitioned into $G_s$ selectable groups. A group is a portion of one sender's task information that the policy selects as a whole. For a feature map with $C_s$ channels and spatial size $H_s\times W_s$, a channel group contains several channels over the full map; a spatial group contains all channels within one region. Detection and segmentation use channel groups. For example, dividing a 64-channel map into 16 equal groups gives four channels per group; selecting one group shares all spatial values in those four channels. For motion prediction, each sender groups together the past observations of objects currently located in the same region. The policy jointly chooses how many groups each sender shares for each task and which groups to send.

Each selected dense message is broadcast once. Receivers combine their local features with delivered peer features. Separate receiver caches retain groups for at most $F$ frames from generation; delayed updates can affect subsequent predictions. Task dependencies are preserved: changing detection information changes tracks used for motion prediction. We measure communication volume as the total serialized bytes of transmitted task messages, including headers. For detection and segmentation messages, the header identifies the sender, task, and frame and tells the receiver the feature-map dimensions and how many groups were sent.
% \hasin{can we add a sentence what info header contains? A non-comm or non-system people may not be familiar with this.}

% For a $T$-frame training scene, let $B_t$ and $B_t^{\mathrm{all}}$ denote transmitted task-message bytes and full-sharing bytes at frame $t$. \hasin{Elaborate more like "$B_t^{\mathrm{all}}$ denotes the total communication volume in bytes when features from all spatial regions for all tasks are shared. We call this "all-on" sharing. $B_t$ denotes the transmitted task-message bytes by our policy." - something like that. Because you use the term "all-on" later on, it is better to define "all-on" as well.} 
For a $T$-frame training scene, let $B_t$ denote the total task-message bytes that peers broadcast under the policy at frame $t$. Under \emph{all-on} sharing, every peer broadcasts all groups for every task; $B_t^{\mathrm{all}}$ denotes the corresponding byte count at the same frame. We measure trajectory quality with average displacement error (ADE), denoted by $E$, and collision rate, denoted by $C$~\citep{hu2023uniad,yu2024univ2x}. ADE is the mean distance between predicted and recorded future positions; collision rate is the fraction of predicted trajectories flagged by collision check.

Let $E_L$, $E_A$, and $C_A$ denote the scene's local-only ADE, all-on ADE, and all-on collision rate, with collision rates expressed as fractions. We train the policy $\pi_\theta$ to minimize the mean communication fraction while retaining at least a fraction $\alpha$ of the ADE improvement from local-only to all-on. We allow the predicted collision rate to exceed the all-on rate by at most $\Delta_C$:

\begin{equation}
   \begin{aligned}
   &\min_\theta\;
   \mathbb E_{\pi_\theta}\!\left[\frac{1}{T}\sum_{t=0}^{T-1}\frac{B_t}{B_t^{\mathrm{all}}}\right]
   \\
   &\text{s.t.}\quad E(\pi_\theta)\leq E_L-\alpha(E_L-E_A),\\
   &\phantom{\text{s.t.}\quad} C(\pi_\theta)\leq C_A+\Delta_C.
   \end{aligned}
   \label{eq:objective}
  \end{equation}

During training, exceeding either limit increases its corresponding penalty weight.

\subsection{Trajectory planner}
\label{sec:planner}

To evaluate sharing decisions, we use a separately trained trajectory planner that combines task predictions, their availability and age, ego speed, and a navigation command. The detection-and-segmentation branch forms the base planner, which uses query-based attention to refine and score candidate trajectories and selects the highest-scoring one~\citep{yu2024univ2x}. A motion branch adds a bounded correction to this selected trajectory when motion information is available. We train the base planner first, then fit the motion branch while keeping the base planner fixed. We train the planner on recorded trajectories with collision feedback. To discourage added task information from worsening the predicted path, we use a margin-based loss that compares predictions with and without that information. \textcolor{black}{The planner is trained independently of the communication policies, then frozen and shared across all methods in the main comparisons. Appendix~\ref{app:planner} details the architecture and training losses; Appendix~\ref{app:planner-sensitivity} reports sensitivity experiments with alternative planners.}

\subsection{Rate and group selection}
\label{sec:policy}
\textcolor{black}{A joint communication controller runs \rlname{} at planning agent $i$, using one recurrent policy for all senders and tasks (Appendix~\ref{app:protocol}).} Agent $i$ broadcasts instructions specifying which groups each peer should send for each task, and peers transmit those groups. We assume same-frame exchange of controller inputs and decisions; modeled delays apply to task messages. The scene vector $o_t$ summarizes predicted objects, task uncertainty, the information receivers already hold, and recent communication. It also records pending deliveries (detection or segmentation messages already sent but not yet available at a receiver), the planning agent's speed, and its navigation command. For group $g$ of task $s$ at sender $j$ and frame $t$, the policy uses a descriptor vector $c_{t,j,s,g}$. For detection and segmentation, it measures feature strength using absolute activations and change using absolute differences from the preceding frame. Uncertainty is the normalized entropy of the predicted class probabilities, $-\sum_{k=1}^{K}p_k\log p_k/\log K$, where $p_k$ is the probability of class $k$. Cost is the byte count for sending the group alone relative to sending the full task message. Freshness records the fraction of receivers with a valid copy and the mean and maximum age of those copies, measured from generation. For motion, the descriptor instead summarizes tracked objects in the region, including their count, speed, and the time since the group was last selected. Dense descriptors also estimate how task predictions change when features are removed, using feature-gradient products~\citep{molchanov2017pruning}. \textcolor{black}{We cache gradient-based descriptors for training replays and recompute them at each frame during evaluation.}

A gated recurrent unit (GRU), a learned memory module~\citep{cho2014gru}, combines $o_t$ with the previous context $h_{t-1}$ to produce updated context $h_t=\operatorname{GRU}(o_t,h_{t-1})$, starting from $h_{-1}=0$. Task-specific output modules share this context and reuse their weights across senders. For each sender and task, the rate module uses the mean group descriptor to choose how many information groups to send. Each group is a portion of task information, such as feature channels, which policy selects and sends together. The utility module assigns each group a learned score indicating its transmission priority. These scores guide which groups are selected within chosen amount:

   \begin{equation}
   \begin{gathered}
   \bar c_{t,j,s}=\frac{1}{G_s}\sum_{g=1}^{G_s}c_{t,j,s,g},
   \\
   p_{t,j,s}=\operatorname{softmax}\!\left(a_s(h_t,\bar c_{t,j,s})\right),\\
   \rho_{t,j,s}\sim p_{t,j,s},
   \qquad k_{t,j,s}=G_s\rho_{t,j,s},
   \\ u_{t,j,s,g}=f_s(h_t,c_{t,j,s,g}).
   \end{gathered}
   \label{eq:rates}
  \end{equation}

  Here $a_s$ and $f_s$ are task-specific rate and group-scoring modules. The distribution $p_{t,j,s}$ assigns probabilities to allowed fractions in $\mathcal R_s\subseteq[0,1]$. The sampled fraction $\rho_{t,j,s}$ determines how many groups sender $j$ transmits for task $s$ at frame $t$: $k_{t,j,s}=G_s\rho_{t,j,s}$. Allowed fractions ensure that $k_{t,j,s}$ is an integer. The score $u_{t,j,s,g}$ determines each group's selection probability. During training, the policy samples a rate and $k$ distinct groups using their scores. Suppressing time, sender, and task indices, the probability of the ordered group choices is
  \begin{equation}
   \begin{aligned}
   &p(g_1,\ldots,g_k\mid\rho,h,c)
   =
   \prod_{\ell=1}^{k}
   \frac{\exp(u_{g_\ell})}
   {\sum_{g\in\mathcal G_s\setminus\{g_1,\ldots,g_{\ell-1}\}}\exp(u_g)}.
   \end{aligned}
   \label{eq:groups}
  \end{equation}
  
  Here $\mathcal G_s=\{1,\ldots,G_s\}$, $c$ collects the sender-task pair's descriptors, and $g_\ell$ is its $\ell$th selected group. Sampling order defines the training likelihood, and the selected set determines the transmitted groups. Evaluation chooses the most likely rate and the highest-scoring groups. Equal fractions can have different byte costs across tasks, so training charges actual serialized messages. Joint planning feedback couples these choices across tasks and time.

\subsection{Policy training}
\label{sec:training}
We train with proximal policy optimization (PPO)~\citep{schulman2017ppo}. The local-only, all-on, and policy-controlled replays each maintain their own message state and link detections across frames to form object tracks. The policy uses track summaries, such as object counts and speeds, to choose which histories to share. The motion predictor uses the available histories to forecast object movement for the planner. Let $E_t$ be the frame's ADE and $s_E>0$ a fixed distance scale. For collision feedback, we compute a score between 0 and 1 at each predicted future position, increasing as the agent approaches or overlaps an obstacle. Its mean over valid future positions is $\bar q_t$. The rewards are
\begin{equation}
 r_t^V=-B_t/B_t^{\mathrm{all}},\quad r_t^E=-E_t/s_E,\quad r_t^C=-\bar q_t.
 \label{eq:rewards}
\end{equation}

Mean score gives collision feedback during training. $C$ is fraction of trajectories whose score reaches $0.5$ at any valid future position. Recorded future trajectories and obstacles provide reward targets after prediction.

A training-only critic uses the scene vector $o_t$ and its own memory to estimate $v_t^j$, the discounted sum of future rewards for each component $j\in\{V,E,C\}$. Generalized advantage estimation~\citep{schulman2016gae} computes

  \begin{equation}
   \delta_t^j=r_t^j+\gamma v_{t+1}^j-v_t^j,\quad A_t^j=\delta_t^j+\gamma\lambda A_{t+1}^j.
   \label{eq:gae}
  \end{equation}

Here $\delta_t^j$ is the critic's one-step prediction error, $\gamma$ discounts future rewards, and $\lambda$ controls the weighting of later prediction errors. We compute these quantities backward through the $T$-frame scene, with $v_T^j=A_T^j=0$. Each advantage $A_t^j$ estimates how much better or worse the sharing decision performed than expected, accounting for later rewards. PPO uses weighted combination,
\begin{equation}
   A_t=A_t^V+\mu_E A_t^E+\mu_C A_t^C,
   \label{eq:advantage}
  \end{equation}

  where $\mu_E,\mu_C\geq0$ are weights for trajectory-error and collision-score penalties and are updated after each scene using the quality targets through a Lagrangian-style update~\citep{stooke2020pid}:
  \begin{equation}
   \begin{aligned}
   \mu_E \leftarrow
   &\quad\left[\mu_E+\eta_\mu\left(E-\left[E_L-\alpha(E_L-E_A)\right]\right)\right]_+,\\
   &\mu_C \leftarrow
   \left[\mu_C+\eta_\mu\left(C-[C_A+\Delta_C]\right)\right]_+.
   \end{aligned}
   \label{eq:penalty-update}
  \end{equation}

  Here $E$ and $C$ are the measured scene ADE and collision rate, with collision rates expressed as fractions; $\eta_\mu$ is the update step size, and $[x]_+=\max(0,x)$. Each PPO update uses one scene. We normalize $A_t$ within that scene before the clipped PPO update. Recurrent states are detached between frames, so recurrent gradients cover one step, while rewards from later frames contribute to the advantages. The training-only critic uses the scene vector and its own recurrent memory. Appendix~\ref{app:policy} provides further details on the RL policy, rate and group selection, and training.

\subsection{Rules for skipping updates}
\label{sec:rules}
After freezing \rlname{}, paired training-scene trials compare the policy with and without eligible updates omitted for a fixed interval. Both runs start from the same state and continue through the remaining scene, measuring saved bytes and changes in ADE and collision rate, including later tracking and planning effects. We derive conditions on current measurements and recent history that save bytes with small trajectory-error changes and no observed increase in predicted collision rate in these training trials.

At frame $t$, the frozen policy selects a set of groups $S_{t,j,s}$ for sender $j$ and task $s$. A lightweight controller determines whether any of these transmissions can be skipped by evaluating rule-specific conditions on current and recent scene measurements, such as prediction uncertainty and the availability of previously received features. Among the selected groups, a subset $\mathcal E_{t,j,s}\subseteq S_{t,j,s}$ is eligible for omission if every receiver already stores a previously received version of each group generated within the past $F_{\mathrm r}$ frames. Here, $F_{\mathrm r}$ denotes the maximum permissible age of the stored information for skipping a transmission, with $F_{\mathrm r} \leq F$ (cache lifetime). Eligible groups are prioritized for omission in ascending order of their maximum age across receivers. Ties are resolved by prioritizing groups with smaller feature changes, lower estimated influence on task predictions, and lower policy-assigned utility scores, in that order. Any remaining ties are resolved using the group index. The matching rule with greatest fitted mean byte saving supplies $d_{t,s}$, the omission limit per sender and task; this is zero when no rule is active or required history is unavailable. The omitted and transmitted sets are
  \begin{equation}
   \begin{aligned}
   O_{t,j,s}
   &= \operatorname{First}_{d_{t,s}}\!\left(\mathcal E_{t,j,s}\right),\\
   S^{\mathrm{send}}_{t,j,s}
   &= S_{t,j,s}\setminus O_{t,j,s},
   \end{aligned}
   \label{eq:rule-filter}
  \end{equation}
  
  where $\operatorname{First}_d$ returns the first $d$ eligible groups, or all if fewer exist. Rules filter detection and segmentation; motion retains the policy's selection and its dependence on detection. Appendix~\ref{app:rules} details the motivation, trials, rule discovery, fitting, and execution.

%% file: sections/experiments_revision.tex
\section{Experiments}
\label{sec:experiments}
\vspace{-0.7em}
We evaluate \methodname{} on the \textcolor{black}{V2X-Sim test set} to answer three questions: (1) Does sharing information from multiple tasks together improve trajectory planning? (2) How does \methodname{} compare with separate task policies and existing methods in communication volume and planning quality? (3) How do policy components, update-skipping rules, planner choice, and speed inputs affect these results?
  
\subsection{Experimental setup}
\label{sec:experiment-setup}
\label{sec:metrics}
We use vehicle-only V2X-Sim~\citep{li2022v2xsim}, with up to five vehicles per scene. \textcolor{black}{We train on 79 scenes, select RL checkpoint using the validation scenes, and evaluate the policy on unseen test scenes.} At each step, the planner predicts the vehicle's path over the next three seconds.

For \methodname{}, frozen DiscoNet models~\citep{li2021disconet} provide detection and segmentation. AB3DMOT~\citep{weng2020ab3dmot} links detections over time to build object histories used by CMP for motion prediction~\citep{wang2025cmp}. Each method supplies the planner with task predictions based on its local observations and received information.  \textcolor{black}{All methods/baselines use the same frozen planner, ego-speed calculation, and evaluation protocol.}
\vspace{-0.2em}

\paragraph{Metrics.}
After predicting a three-second path using the planner, we compare it with the vehicle's recorded path over that interval~\citep{hu2023uniad,yu2024univ2x}. ADE, denoted by $E$, is the mean distance between predicted and recorded positions. Collision rate is the percentage of predicted paths that intersect an obstacle at its recorded position at the same time.

Local-only uses the planning vehicle's own observations, while all-on also receives complete task information from all peers. \textcolor{black}{Their ADE values are $E_L=\LocalADE$\,m and $E_A=\FullADE$\,m, respectively.} We report retained gain: percentage of error reduction relative to that provided by all-on, that each method yields:
\begin{equation}
G(E)=100\frac{E_L-E}{E_L-E_A}.
\label{eq:gain}
\end{equation}
Note that matching local-only gives 0\% retained gain; matching all-on gives 100\%. The extreme collision rates (from local and all on) are \LocalCol\% and \FullCol\%, respectively. Appendix~\ref{app:metrics} provides the metric definitions.

Communication volume is the total transmitted bytes as a percentage of the bytes transmitted under all-on broadcasting, including handshake messages, headers, and selection indices. Each broadcast is counted once, and each directed response counted separately. \textcolor{black}{Appendix~\ref{app:controller-overhead} reports communication overhead for controller inputs and sharing decisions.}
\vspace{-0.7em}

\paragraph{Implementation.}
Detection and segmentation feature maps have 256 and 512 channels, respectively, on a $32\times32$ spatial grid. Each map is divided into 16 equal groups of consecutive channels, with 16 channels per detection group and 32 per segmentation group. For motion, a $4\times4$ grid divides objects into 16 regions based on their current positions. Selecting a region shares the histories of all objects in it, with 10 time steps and 11 values per step. For each of the three tasks, the policy instructs each sender to transmit 0\%, 25\%, 50\%, 75\%, or 100\% of its 16 groups at each time step; for example, 25\% means four groups. The planner predicts 15 positions at 0.2-second intervals. For policy training, we set $\alpha=0.90$ and $\Delta_C=0.01$, targeting at least 90\% of the all-on ADE improvement over local-only and allowing at most a one-percentage-point increase in predicted collision rate over all-on.
\vspace{-0.7em}

\paragraph{Communication delays.}
During training and evaluation, detection and segmentation messages receive reproducible delays sampled uniformly from $[0,300)$\,ms~\citep{lei2022syncnet,yang2023how2comm}. Messages are processed every 200\,ms. Receivers can use stored information until it is 1s old. For motion prediction, we simulate delayed information by withholding each peer's object observations from the most recent 0.4\,s. Between updates, the planner keeps using the earlier prediction of where object is expected to move. That prediction can be reused for at most one second after it was made. Appendices~\ref{app:protocol} and~\ref{sec:delay-results} provide protocol details and delay ablations, respectively.
\vspace{-0.7em}

\paragraph{Update-skipping rules.}
We fit multiple rules on a subset of training scenes and select the rule library using held-out training scenes. The library is frozen before evaluation on the test set. At runtime, the controller checks whether current scene conditions and history match a rule. A matching rule can skip policy-selected updates only when every receiver already holds a copy no more than 0.4\,s old.
\vspace{-0.7em}

\paragraph{Baselines.}
We compare \methodname{} with adapted versions of CooperTrim, Where2comm, When2com, and Who2com. Each baseline selects information separately for detection and segmentation, while sharing all motion information. Where2comm uses a 40\% feature-sharing budget. For When2com and Who2com, we adapt their training protocols to jointly train task models and communication selectors. \textcolor{black}{We also compare with separate PPO policies for the three tasks, using the same inputs, planning reward, and training settings as \rlname{}, with matched total model capacity.}
\vspace{-0.7em}

\paragraph{Settings.}
We report results for learned policy (\rlname{}) and for it with update-skipping rules (\methodname{}).
\vspace{-0.5em}

\subsection{Task combinations}
\vspace{-0.2em}
\label{sec:task-combinations}
We test whether sharing information from one or two tasks can match the planning quality of sharing information from all three. Relating to each row in Table~\ref{tab:tasks}, peers share all information from the tasks in Column 1, which the vehicle uses alongside its own detection and segmentation results. Sharing information on all three tasks yields lowest ADE. Motion sharing alone slightly increases ADE over local-only, but reduces ADE when combined with detection or segmentation. These results show that sharing all three outperforms every single task and pair. These results motivate communication decisions that consider tasks together.

\begin{table}[h]
      \centering\small
      \setlength{\tabcolsep}{6pt}
      \caption{\textcolor{black}{Task sharing combinations. Combining all three tasks improves trajectory planning quality over any single task or pair. Rate is the mean aggregate Mbps across all transmitting agents and tasks shared. Volume, gain, and collision are in \%.}}
      \label{tab:tasks}
      \adjustbox{max width=\linewidth}{
        \begin{tabular}{@{}lccccc@{}}
          \toprule
          \textbf{Coop. tasks} & \textbf{Rate (Mbps) $\downarrow$} & \textbf{Volume $\downarrow$} & \textbf{Gain $\uparrow$} & \textbf{ADE (m) $\downarrow$} & \textbf{Collision $\downarrow$} \\
          \midrule
          Det & 125.84 & \DetRow \\
          Seg & 251.67 & \SegRow \\
          Motion & \textbf{0.33} & \textbf{\MotVol} & \MotGain & \MotADE & \MotCol \\
          Det + Seg & 377.51 & \DetSegVol & \DetSegGain & \DetSegADE & \DetSegCol \\
          Det + Motion & 126.24 & \DetMotRow \\
          Seg + Motion & 252.00 & \SegMotRow \\
          All three & 377.90 & \AllTasksVol & \textbf{\AllTasksGain} & \textbf{\AllTasksADE} & \textbf{\AllTasksCol} \\
          \bottomrule
        \end{tabular}
      }
  \end{table}

\subsection{Main results}
\label{sec:main-results}
\vspace{-0.2em}
\paragraph{\methodname{} improves planning quality-communication volume tradeoff.}
Table~\ref{tab:main} shows that \methodname{} achieves higher gain at lower communication volume than most baselines that select information independently for each task. \methodname{} uses $\approx69\%$ less communication volume than CooperTrim, with comparable ADE and slightly higher collision rate. Compared with Where2comm, When2com, and Who2com, \methodname{} achieves higher retained gain and lower predicted collision rates at lower communication volume.
\vspace{-0.5em}
\paragraph{Joint selection improves planning at similar volume.}
 \textcolor{black}{ Independent PPO uses a separate policy for each task, with the same inputs and reward and matched total model capacity and training settings (Appendix~\ref{app:joint-independent}). At similar communication volume, \rlname{} retains \HighGain\% gain compared with \IndependentGain\% for Independent PPO. Joint selection also lowers ADE from \IndependentADE\,m to \HighADE\,m and predicted collision rate from \IndependentCol\% to \HighCol\%. These results support learning communication decisions jointly across tasks. Across the four reported \rlname{} checkpoints, one per seed, the validation standard deviations were 4.96 percentage points for retained gain and 5.28 for communication volume (Appendix~\ref{app:seed-results}).}

  \begin{table}[h]
    \centering\small
    \caption{\textcolor{black}{Planning results under delayed delivery. \methodname{} reaches near all-on performance with much lower volume.}}
    \vspace{-0.5em}
    \label{tab:main}
      \setlength{\tabcolsep}{6pt}
      \adjustbox{max width=\linewidth}{
        \begin{tabular}{lrrrr}
          \toprule
          \textbf{Method} & \textbf{Volume (\%) $\downarrow$} & \textbf{Gain (\%) $\uparrow$} & \textbf{ADE (m) $\downarrow$} & \textbf{Collision (\%) $\downarrow$} \\
          \midrule
          Local-only & 0.00 & 0.00 & \LocalADE & \LocalCol \\
          All-on broadcast & 100.00 & 100.00 & \FullADE & \FullCol \\
          \midrule
          Where2comm & \WFortyRow \\
          CooperTrim & \CooperVol & \CooperGain & \CooperADE & \textbf{\CooperCol} \\
          When2com & \WhenRow \\
          Who2com & \WhoRow \\
          \midrule
          Independent PPO & \IndependentRow \\
          \rlname{} & \HighVol & \textbf{\HighGain} & \textbf{\HighADE} & \HighCol \\
          \rowcolor{black!7}
          \methodname{} & \textbf{\RuleHighVol} & \RuleHighGain & \RuleHighADE & \RuleHighCol \\
          \bottomrule
        \end{tabular}
      }
      \vspace{-1em}
  \end{table}

\begin{figure}[h]

  \centering
  \includegraphics[width=0.85\textwidth]{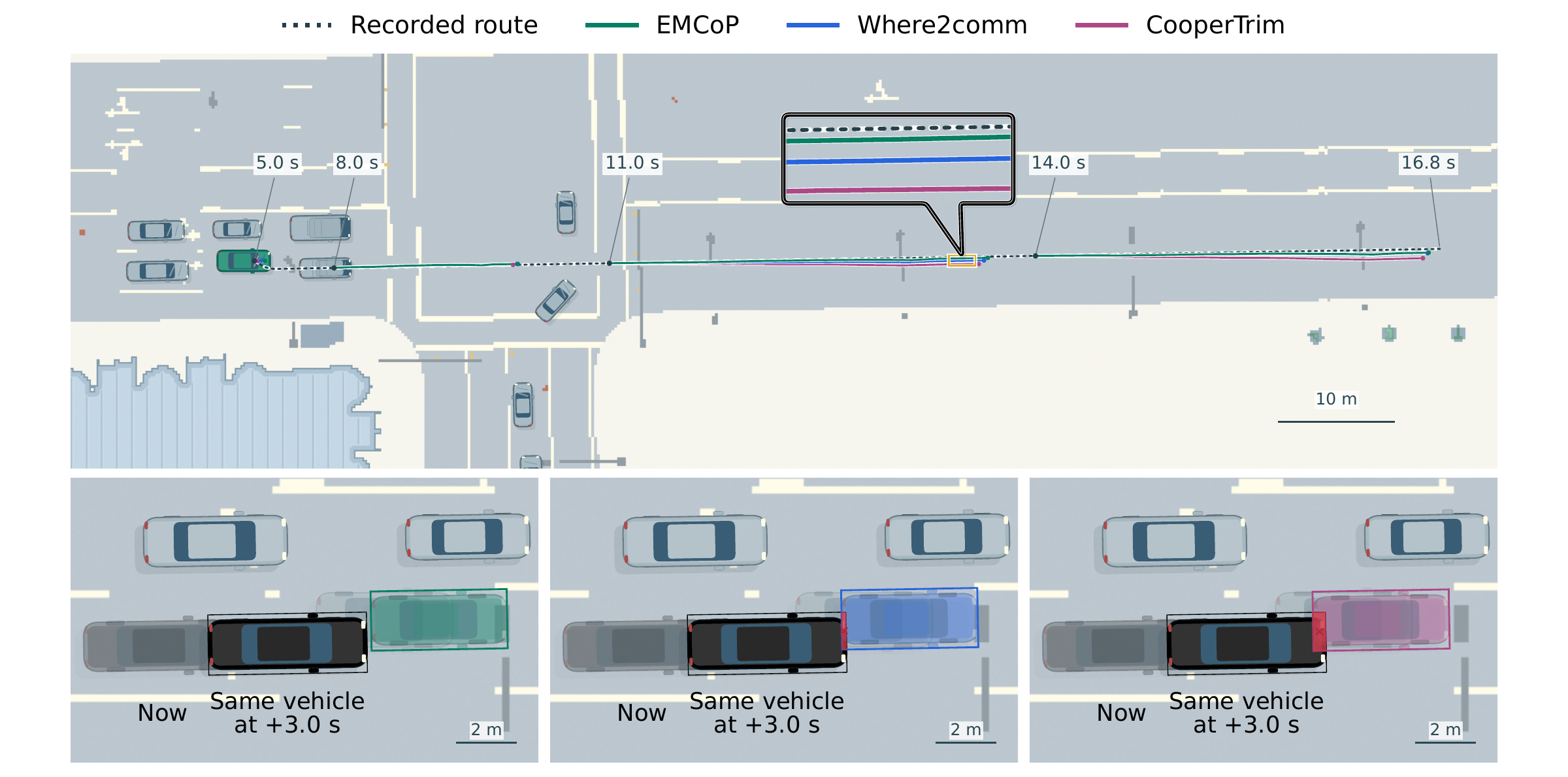}

\caption{\textbf{Qualitative comparison over a sample path from validation set.} \textbf{Top:} The dotted line shows ground-truth (GT) trajectory that methods aim to match. Colored lines show trajectories predicted by each method. \methodname{} is able to match the GT trajectory more closely than baselines. \textbf{Bottom:} Close-ups compare vehicle positions 3s after the predictions made at 5.0\,s under identical traffic: \methodname{} (left), Where2comm (center), and CooperTrim (right). Faint vehicles are current positions; colored vehicles are predicted ego positions; black is another vehicle's future position. Red regions mark collisions. \methodname{} predicts a more accurate path without colliding.}
  \label{fig:qualitative}

\end{figure}

\paragraph{Motion adds planning benefit at little communication cost.}
\textcolor{black}{Table~\ref{tab:tasks} shows that motion sharing alone does not improve ADE over local-only. However, adding motion to other tasks improves planning gain substantially while increasing communication volume by only about 0.1 percentage points. These results motivate joint selection that considers both the combined planning benefit of tasks and their communication costs.}

% \FloatBarrier \Needspace{13\baselineskip}
\begin{wrapfigure}{r}{0.5\linewidth}
    \vspace*{-17pt}
    \centering
    \includegraphics[width=\linewidth]{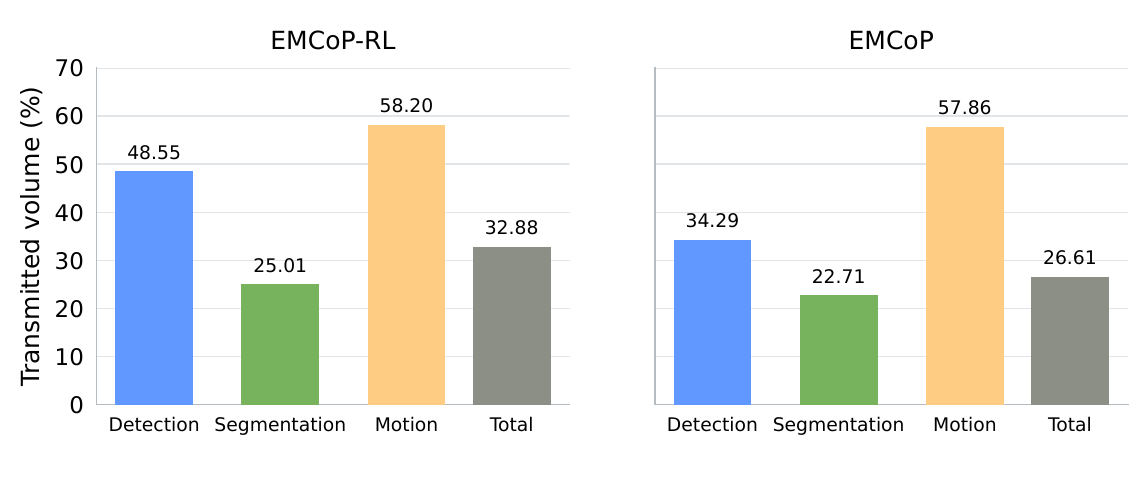}

    \caption{Task volume (\%) relative to each task's all-on bytes; total uses all-on bytes across all tasks.}
    \label{fig:task-volume}
\vspace{-2em}
  \end{wrapfigure}
\vspace{-0.5em}
\paragraph{Update skipping mainly reduces detection communication.}
\textcolor{black}{Figure~\ref{fig:task-volume} shows that most communication saved by the rules comes from detection, with a smaller reduction in segmentation and little change in motion. Total communication volume falls from \HighVol\% to \RuleHighVol\%, while retained planning gain changes from \HighGain\% to \RuleHighGain\%. This might be because recent detection information already captures the object locations needed for planning, making some new detection updates redundant.}

\begin{wraptable}{r}{0.5\linewidth}
\vspace{-0.5em}
      \centering\small
      \captionsetup{margin=0pt}
      \setlength{\tabcolsep}{3pt}
      \caption{Closed-loop results on 18 scenarios. Collisions count episodes with at least one collision.}
      \vspace{-0.7em}
      \label{tab:closed-loop}
      \adjustbox{max width=\linewidth}{
      \begin{tabular}{@{}lccc@{}}
          \toprule
          \textbf{Method} & \textbf{Route deviation (m) $\downarrow$} & \textbf{Collisions $\downarrow$} & \shortstack{\textbf{Rate}\\\textbf{(Mbps) $\downarrow$}} \\
          \midrule
          Where2comm & 1.72 & \textbf{1/18} & 273.50 \\
          CooperTrim & 2.10 & \textbf{1/18} & 223.57 \\
          When2com & 1.85 & 3/18 & 733.62 \\
          Who2com & 2.04 & 3/18 & 366.92 \\
          \rowcolor{black!7}
          \rlname{} & \textbf{1.65} & \textbf{1/18} &
          \textbf{83.16} \\
          \bottomrule
      \end{tabular}
      }
      \vspace{-1em}
\end{wraptable}

\vspace{-2em}
\paragraph{Closed-loop evaluation.}
  \label{sec:closed-loop}
We compare \rlname{} with four baselines on a subset of 18 CARLA scenarios with cruising and stop-and-go traffic. Each method drives for 30\,s using the same frozen planner for steering. To isolate how sharing affects route tracking, all methods use the same 4\,m/s cruise-speed target and local LiDAR braking rule. On these scenarios, \rlname{} has the lowest mean distance from the intended route (1.65\,m) and the lowest communication rate (83.16\,Mbps). It records a collision in one episode, tied with Where2comm and CooperTrim (Table~\ref{tab:closed-loop}). Appendix~\ref{app:closed-loop} gives the full protocol.

\subsection{Qualitative trajectories}
\label{sec:qualitative}

Figure~\ref{fig:qualitative} compares predicted paths from \methodname{}, Where2comm, and CooperTrim on one val scene. At 5.0\,s, \methodname{} achieves ADE of 2.092\,m, compared with 2.256\,m for Where2comm and 2.377\,m for CooperTrim.

% \FloatBarrier
\subsection{Policy ablations}
\label{sec:ablations}

\paragraph {Utilizing recent information reduces update needs.}
  We compare the frozen policy with and without the same rules to test whether recent receiver information can replace selected updates. Skipping these updates reduces communication with only a small ADE penalty and improved collision rates.

\paragraph{Spatial versus channel completeness.} \rlname{} shares selected feature channels with their full spatial maps. We compare this with separately trained policies that share selected spatial regions with all channels, or send or skip whole messages. Channel selection (EMCoP) retains the most planning gain. These results suggest that preserving full spatial information in selected channels benefits planning more than preserving all channels within selected regions.

  \paragraph{Learning sharing amounts avoids excess traffic.}
 \textcolor{black}{Where2comm selects which spatial locations to share under a preset budget. In contrast, \rlname{} learns both how much and which groups to send. To isolate the benefit of learning the amount, we keep the frozen policy's group scores but choose the sharing rate uniformly at random for each sender and task at each frame. For example, a rate of 25\% sends the four highest-scoring groups out of 16. Compared with random rates, learned rates reduce task-message volume from 49.80\% to 32.88\% of all-on communication while slightly increasing retained ADE gain from 91.74\% to 93.12\%.}

\begin{wraptable}{r}{0.5\linewidth}
\vspace{-1.2em}
      \centering\small
      \captionsetup{margin=0pt}
      \caption{\textbf{\methodname{} ablations.} \textcolor{black}{Each component of \methodname{}, including rules, learned rates, and planning feedback improve the quality-volume tradeoff. All values are percentages.}}
      \vspace{-0.7em}
      \label{tab:ablations}
      \setlength{\tabcolsep}{3pt}
      \adjustbox{max width=\linewidth}{
        \begin{tabular}{@{}lccc@{}}
          \toprule
          \textbf{Setting} & \textbf{Volume $\downarrow$} & \textbf{Gain retained $\uparrow$} & \textbf{Collision $\downarrow$} \\
          \midrule
          \rowcolor{black!7}
          \methodname{} & 26.61 & 92.44 & 8.35 \\
          \rlname{} & 32.88 & \textbf{93.12} & 8.59 \\
          \midrule
          Spatial groups & \textbf{12.94} & 22.96 & 10.71 \\
          Whole messages & 41.64 & 33.31 & 11.29 \\
          \midrule
          \begin{tabular}[c]{@{}l@{}}Random rates +\\learned groups\end{tabular}
            & 49.80 & 91.74 & \textbf{7.76} \\
          w/o ADE reward & 50.70 & 89.69 & 8.71 \\
          w/o collision reward & 32.67 & 90.63 & 8.71 \\
          Causal speed & 32.88 & 92.57 & 9.29 \\
          \bottomrule
        \end{tabular}
      }
\vspace{-1em}
\end{wraptable}

\paragraph{Planning feedback provides complementary guidance.}
  We retrain with either ADE or collision feedback removed. Removing ADE feedback increases communication while reducing retained planning gain. Removing collision feedback leaves communication similar but reduces retained gain and slightly increases predicted collision rate. This shows that collision feedback alone does not capture path accuracy, while ADE alone does not directly measure obstacle conflicts. Combining both signals helps guide sharing toward information that supports accurate paths with fewer predicted collisions at a lower communication cost.

\paragraph{Causal speed inputs preserve retained planning gain.}
\textcolor{black}{We evaluate the frozen policy and planner using speed estimated from current and previous positions, instead of current and next positions. Causal speed largely preserves retained planning gain and communication savings, with a modest increase in predicted collision rate. Appendix~\ref{app:causal-speed} compares \methodname{} with all baselines using causal speed inputs.}

Table~\ref{tab:ablations} summarizes the results for these settings.

\FloatBarrier

%% file: sections/conclusion.tex
\section{Conclusion}
\label{sec:conclusion}

The idea behind \methodname{} is to coordinate sharing across tasks according to their combined benefit for the planned path, avoiding transmissions that add little beyond information already available. \methodname{} learns what each task shares using scene information, recent history, and planning feedback, then applies lightweight rules to skip unnecessary updates. \methodname{} transmits only \RuleHighVol\% of the communication volume required to broadcast all task information, while retaining \RuleHighGain\% of the reduction in path error that full sharing provides over local observations alone.

%% file: sections/appendix_revision.tex
\section{Supporting Experiments}
\label{app:supporting}

\subsection{Planning quality and communication}

\begin{figure}[h]
  \centering
  \includegraphics[width=0.82\linewidth]{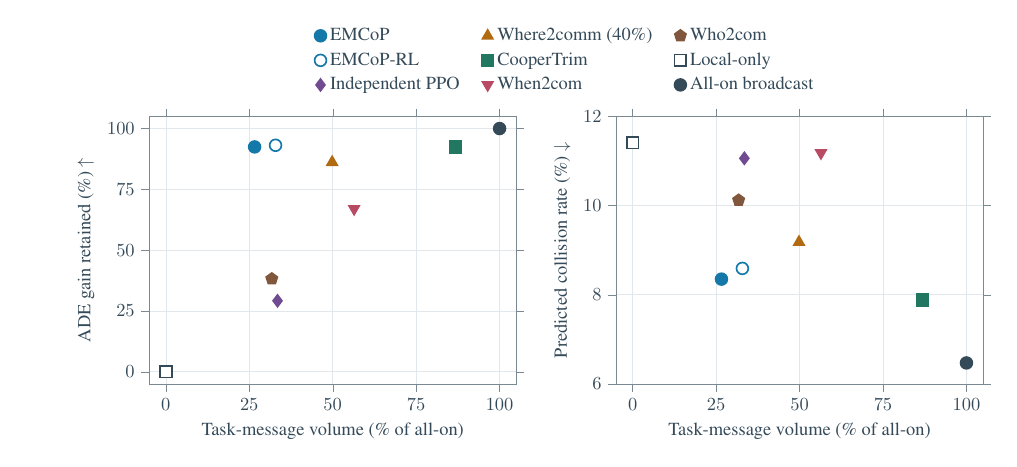}
  \caption{\textbf{Planning quality versus communication on the V2X-Sim test set.} ADE gain retained (left) and predicted collision rate (right) are plotted against task-message volume as a percentage of all-on volume. \methodname{} retains comparable or better ADE gain compared with baselines while transmitting much fewer bytes.}
  \label{fig:tradeoff}
\end{figure}

Figure~\ref{fig:tradeoff} shows that \methodname{} achieves lower ADE and lower predicted collision rates than Where2comm, When2com, Who2com, and Independent PPO while transmitting fewer bytes. Update skipping reduces task-message volume from \HighVol\% to \RuleHighVol\% of all-on volume. \methodname{} also achieves comparable ADE to CooperTrim with $\approx69\%$ fewer bytes (Table~\ref{tab:main}).

\subsection{Communication delay}
\label{sec:delay-results}

\begin{figure}[h]
  \centering
  \includegraphics[width=0.74\linewidth]{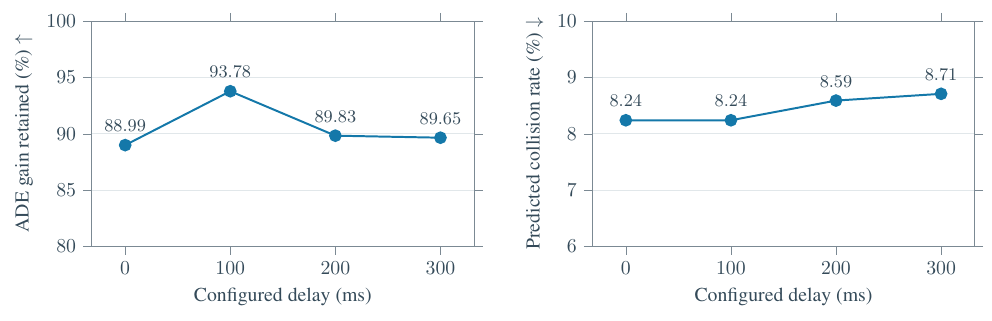}
  \caption{\textbf{Planning quality under communication delay.} \rlname{} retains approximately 89-94\% of the all-on ADE gain (left), with predicted collision rates below 9\% at every tested delay (right). At both 0 and 100\,ms configured delay, detection and segmentation messages first become available in the next 200\,ms replay frame (Eq.~\ref{eq:arrival}).}

  \label{fig:delay}
\end{figure}

Figure~\ref{fig:delay} evaluates the frozen \rlname{} policy without update skipping at four fixed communication delays on the V2X-Sim test set. Even at 300\,ms, \rlname{} retains 89.65\% of the planning gain using 32.69\% of all-on communication. Across the four settings, ADE varies by less than 0.5\,cm, while the predicted collision rate rises from 8.24\% at 0\,ms to 8.71\% at 300\,ms. Gain and volume use the same local-only and all-on references as Table~\ref{tab:main}.

The slight improvement at 100\,ms over 0\,ms is largely attributable to a single scene, which accounts for 85\% of the overall ADE difference of just 4.82\,mm. Both settings yield identical predicted collision rates.

\subsection{Joint versus independent task policies}
\label{app:joint-independent}

Independent PPO uses three recurrent policies at the planning agent, one each for detection, segmentation, and motion prediction. Each policy receives the same scene observation as \rlname{} and the group descriptors for its own task. It chooses both the sharing rate and the groups to send for each sender. The three policies share no actor weights or recurrent state. Together, the three actors have within 0.5\% of the parameter count of \rlname{}, so the joint policy achieves its higher retained gain at comparable model capacity.

  We train the three policies together. At each frame, their combined transmissions determine the planning outcome and byte cost. A shared training-only critic estimates the same advantage for all three policies from transmitted bytes, ADE, and collision feedback. Each policy uses that advantage in its own PPO update. Both methods use the same training scenes in the same order, frozen task models and planner, rate choices, quality targets, and delivery protocol. Both EMCoP-RL and the Independent PPO checkpoints are chosen on the validation set and finally evaluated on the official test set without update-skipping rules. Neither method has a fixed byte budget; both minimize volume under same quality targets.
  \paragraph{Joint allocation retains more planning gain at similar volume.}
  As Table~\ref{tab:main} shows, \rlname{} retains 93.12\% of the all-on ADE gain using 32.88\% of all-on communication. Independent PPO retains 29.17\% using 33.47\%. At nearly the same byte cost, choosing what to share jointly across tasks lowers ADE from 0.6753\,m to 0.6109\,m and predicted collision rate from 11.06\% to 8.59\%.

\subsection{Closed-Loop Evaluation}
\label{app:closed-loop}

Table~\ref{tab:closed-loop} reports closed-loop results for an 18-scenario subset spanning Town01, Town03, Town04, and Town05 in CARLA, with cruising and stop-and-go traffic. Each method starts from the same conditions within a scenario and drives for 30\,s. Every 0.2\,s, the frozen planner uses local observations and received information to predict a path. That path guides steering, so the vehicle's actions affect what it observes next. To compare how sharing decisions affect route tracking under the same speed-control policy, all methods use a common 4\,m/s cruise-speed target and the same braking rule based on local LiDAR. Actual speeds can still differ as vehicles follow different paths. For each scenario $s$, we form the intended route $\mathcal{R}_s$ by connecting consecutive CARLA waypoints with straight line segments in the ground plane. Let $\mathbf{p}_{s,t}$ be the vehicle's actual position at the end of the $t$th 0.2\,s interval. We measure the shortest distance from each position to any point on the route, then average over all $T=150$ positions from 0.2\,s through 30\,s and all $S=18$ scenarios:
  \begin{equation}
  D_{\mathrm{route}}
  = \frac{1}{S}\sum_{s=1}^{S}\frac{1}{T}\sum_{t=1}^{T}
    \min_{\mathbf{q}\in\mathcal{R}_s}
    \left\|\mathbf{p}_{s,t}-\mathbf{q}\right\|_2 .
  \label{eq:closed-loop-route-deviation}
  \end{equation}
  A lower value means the vehicle stayed closer to its intended route, regardless of how far it progressed along it. A collision episode is one in which CARLA records at least one collision.

  \paragraph{Closer route tracking at a lower communication rate.}
  On these 18 scenarios, \rlname{} achieves the lowest mean route deviation: 1.65\,m, compared with 1.72\,m for Where2comm, 2.10\,m for CooperTrim, 1.85\,m for When2com, and 2.04\,m for Who2com. \rlname{}, Where2comm, and CooperTrim each record one collision episode, whereas When2com and Who2com each record three. \rlname{} transmits at 83.16\,Mbps, compared with 223.57-733.62\,Mbps for the external baselines. Thus, it achieves closer route tracking and a joint-lowest collision count while reducing communication by approximately 63-89\% relative to these baselines.

\subsection{Causal speed inputs}
\label{app:causal-speed}

The main comparison uses speed estimated from current and next recorded positions for all methods. To test sensitivity to this convention, we evaluate the frozen models using only current and previous positions:
  \begin{equation}
  v_t=\frac{\|\mathbf{p}_t-\mathbf{p}_{t-1}\|_2}{\Delta t},
  \qquad \Delta t=0.2\,\mathrm{s},
  \label{eq:causal-speed}
  \end{equation}
  where $\mathbf{p}_t$ is the planning vehicle's ground-plane position. We use zero speed at the first frame and whenever two consecutive valid positions are unavailable. This calculation requires no future position.

  We evaluate all methods on the official test set without retraining or checkpoint reselection. Task models, planner weights, navigation commands, communication settings, and delivery delays remain unchanged, isolating the effect of the speed input.

  \begin{table}[h]
      \centering\small
      \caption{Test-set results with causal speed inputs. Volume is relative to all-on task-message bytes. Collision denotes predicted trajectory overlap. All values are percentages.}
      \label{tab:causal-speed}
      \setlength{\tabcolsep}{5pt}
      \begin{tabular}{@{}lrrr@{}}
          \toprule
          Method & Volume $\downarrow$ & Gain retained $\uparrow$ & Collision $\downarrow$ \\
          \midrule
          Local-only & 0.00 & 0.00 & 12.12 \\
          All-on broadcast & 100.00 & 100.00 & 7.53 \\
          \midrule
          Where2comm & 49.84 & 86.62 & 10.47 \\
          CooperTrim & 86.83 & 92.00 & \textbf{8.82} \\
          When2com & 56.42 & 67.39 & 11.65 \\
          Who2com & 31.76 & 38.32 & 10.82 \\
          Independent PPO & 33.47 & 29.22 & 11.53 \\
          \midrule
          \rlname{} & 32.88 & \textbf{92.57} & 9.29 \\
          \methodname{} & \textbf{26.62} & 91.97 & 9.41 \\
          \bottomrule
      \end{tabular}
  \end{table}

  \paragraph{Causal speed preserves the planning--communication advantage.}
  Table~\ref{tab:causal-speed} shows that \methodname{} retains nearly the same planning gain as CooperTrim (91.97\% versus 92.00\%) using approximately 69\% less communication, with predicted collision rates of 9.41\% and 8.82\%, respectively. It also achieves higher retained gain and lower predicted collision rates than Where2comm, When2com, and Who2com at lower volume. At similar communication volumes, \rlname{} retains 92.57\% gain compared with 29.22\% for Independent PPO. These show that the results remain similar and the communication savings and advantage of joint allocation persist when speed is estimated without future positions.

\subsection{Native task quality}
\label{sec:native}
Table~\ref{tab:native} shows improved detection AP@0.5, segmentation mIoU, and motion coverage over local outputs under \rlname{} before update skipping. The policy approaches all-on detection and segmentation quality while using 32.88\% of all-on communication. Coverage is the fraction of eligible targets with matched forecasts. Motion minADE and minFDE independently minimize mean and final-position errors across predicted paths per matched target. All-on produces forecasts for more targets, so its motion errors are measured over a different set. Lower motion errors alone therefore do not establish better prediction if fewer targets receive forecasts. Appendix~\ref{app:metrics} defines these metrics and coverage-aware error.

  \begin{table}[h]
    \centering\small
    \caption{Test-set task quality under \rlname{}'s selected groups. The policy improves detection, segmentation, and motion coverage over local outputs. AP, mIoU, and coverage are percentages; motion errors are meters and conditional on matched targets. Local motion is a task diagnostic.}
    \label{tab:native}
    \begin{tabular}{lrrrrr}
      \toprule
      Setting & AP@0.5 $\uparrow$ & mIoU $\uparrow$ & Coverage $\uparrow$ & minADE $\downarrow$ & minFDE $\downarrow$ \\
      \midrule
      Local task outputs & 44.25 & 34.35 & 3.91 & \textbf{2.105} & \textbf{3.112} \\
      \rlname{} & 58.67 & 41.11 & 14.69 & 3.122 & 5.221 \\
      All-on task outputs & \textbf{60.17} & \textbf{41.49} & \textbf{19.48} & 3.158 & 5.364 \\
      \bottomrule
    \end{tabular}
  \end{table}

\subsection{Validation results across policy checkpoints}
  \label{app:seed-results}

  Across four \rlname{} checkpoints from distinct training seeds, mean retained gain was $90.22\%$ (sample SD: $4.96$ percentage points), and mean task- message volume was $37.05\%$ of all-on communication (sample SD: $5.28$ percentage points). These validation results exclude update skipping.

\subsection{Comparison with CoDriving}
  \label{app:codriving}

  CoDriving~\citep{liu2024codriving} uses a preliminary path to request features from peers and then predicts a final path from the resulting observations. We retain its nativesettings including its waypoint planner for both steps and train it on the V2X-Sim task inputs. The other methods use the common frozen planner from Table~\ref{tab:main}. We evaluate all methods on the same official test windows, interpolating CoDriving's ten waypoints to the same 15 times over three seconds used to compute ADE. We report communication rate and ADE values for the baselines and our method.

  \begin{table}[h]
    \centering\small
    \caption{Communication rate and three-second ADE on the V2X-Sim test set. Rate is the mean aggregate across all senders and tasks, computed over 200\,ms replay frames using the task-message accounting of Table~\ref{tab:main}, including baseline requests and replies and the same 244-byte charge per motion record.}
    \label{tab:codriving-native}
    \begin{tabular}{@{}lrr@{}}
      \toprule
      Method  & Rate (Mbps) $\downarrow$ & ADE (m) $\downarrow$ \\
      \midrule
      CoDriving        & 391.27 & 1.1474 \\
      \midrule
      Where2comm       & 188.35 & 0.6179 \\
      CooperTrim       & 328.15 & 0.6116 \\
      When2com        & 213.21 & 0.6372 \\
      Who2com          & 120.04 & 0.6662 \\
      Independent PPO  & 126.50 & 0.6753 \\
      \rlname{}        & 124.27 & \textbf{0.6109} \\
      \methodname{}    & \textbf{100.54} & 0.6116 \\
      \bottomrule
    \end{tabular}
  \end{table}

  Table~\ref{tab:codriving-native} shows that \methodname{} transmits at 100.54\,Mbps, 74.3\% below CoDriving's 391.27\,Mbps, and has lower ADE (0.6116 versus 1.1474\,m). Among other baselines, \methodname{} matches CooperTrim's ADE to four decimal places at 100.54 rather than 328.15\,Mbps.

\paragraph{Comparison using a common planner.}
  We also evaluate CoDriving using the same frozen trajectory planner used for \methodname{} and the other baselines in Table~\ref{tab:main}. CoDriving uses this planner both to generate the preliminary path that guides its communication requests and to predict the final path after receiving the requested information. With the planner held fixed, we can compare the fraction of the all-on planning gain that each method retains.

  \begin{table}[h]
    \centering\small
    \caption{CoDriving, \methodname{}, and the other baselines evaluated with the same frozen planner on the official V2X-Sim test set. Volume is relative to all-on communication. Gain is the percentage of the local-only to all-on ADE improvement retained. Collision rate measures predicted trajectory overlap.}
    \label{tab:codriving-shared-planner}
    \setlength{\tabcolsep}{4pt}
    \begin{tabular}{@{}lrrrr@{}}
      \toprule
      Method & Volume (\%) $\downarrow$ & ADE (m) $\downarrow$
             & Gain retained (\%) $\uparrow$ & Collision (\%) $\downarrow$ \\
      \midrule
      Local-only       & 0.00   & \LocalADE & 0.00   & \LocalCol \\
      All-on broadcast & 100.00 & \FullADE  & 100.00 & \FullCol  \\
      \midrule
      Where2comm & \WFortyVol & \WFortyADE & \WFortyGain & \WFortyCol \\
      CooperTrim        & \CooperVol & \CooperADE & \CooperGain & \textbf{\CooperCol} \\
      When2com          & \WhenVol   & \WhenADE   & \WhenGain   & \WhenCol   \\
      Who2com           & \WhoVol    & \WhoADE    & \WhoGain    & \WhoCol    \\
      CoDriving         &      103.28    &      0.6334    &   70.75        &  9.18        \\
      \midrule
      \rlname{}       & \HighVol        & \textbf{\HighADE}        & \textbf{\HighGain}        & \HighCol        \\
      \methodname{}   & \textbf{\RuleHighVol}    & \RuleHighADE    & \RuleHighGain    & \RuleHighCol    \\
      \bottomrule
    \end{tabular}
  \end{table}

  Table~\ref{tab:codriving-shared-planner} shows that \methodname{} retains more of the all-on planning gain than CoDriving while transmitting fewer bytes and achieving a lower predicted collision rate. Thus, its quality-communication advantage persists when both methods use the same planner.

\section{Planner Architecture and Supervision}
\label{app:planner}

\subsection{Inputs and trajectory prediction}

\begin{figure}[h]
  \centering
  \includegraphics[width=\linewidth]{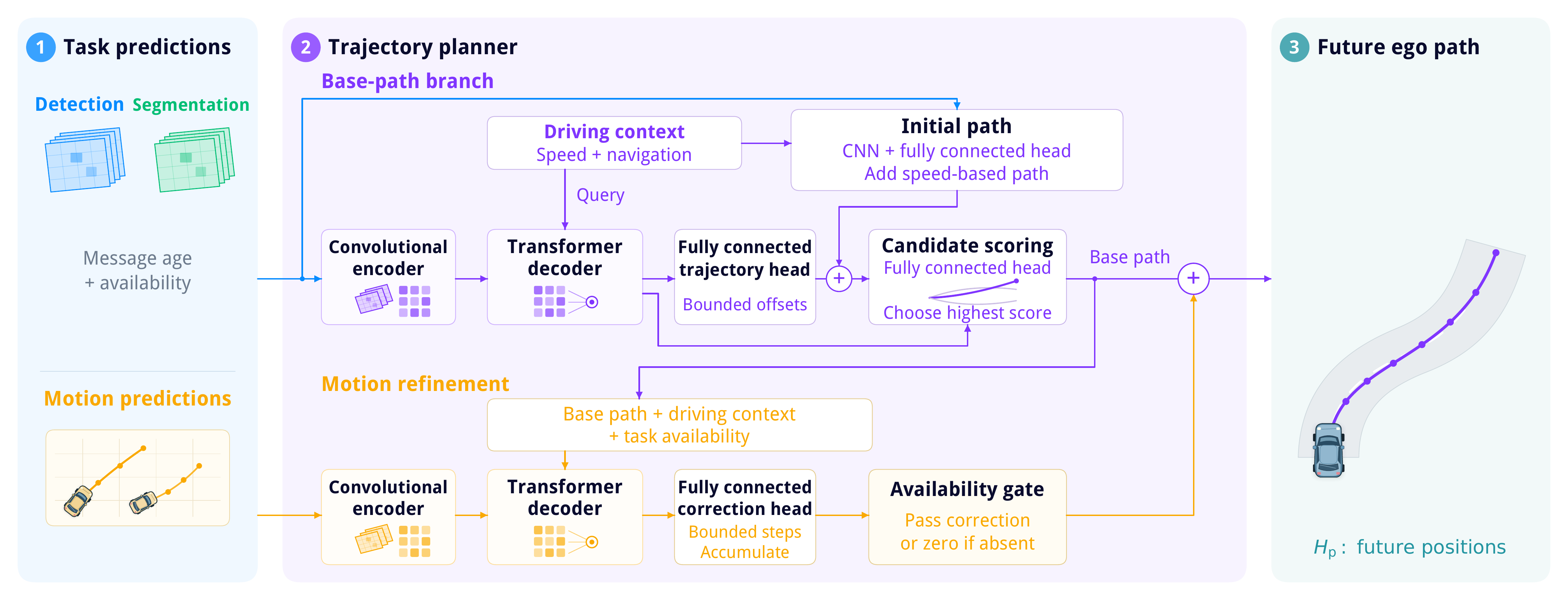}
  \caption{\textbf{Fixed trajectory planner.} Detection and segmentation determine a base path; available motion information adds a bounded correction. This structure lets the same planner evaluate different shared task combinations, with its weights fixed during communication learning.}
  \label{fig:planner}
\end{figure}

The fixed planner in Section~\ref{sec:planner} converts the available task predictions into one future ego path. Figure~\ref{fig:planner} separates its detection-and-segmentation base from the motion correction. The base receives a detection confidence map, eight segmentation probability maps, and four availability and age maps. A convolutional encoder produces 64 scene tokens. A query conditioned on ego speed and the navigation command attends to these tokens, refines three trajectory candidates, and scores them. The highest-scored candidate gives the base trajectory.

The motion raster contains occupancy at one, two, and three seconds; x and y displacements at one and three seconds; and confidence. Both encoders append two coordinate maps, with x increasing across columns and y across rows, each normalized to $[-1,1]$. The motion query combines the base path, speed, command, and detection/segmentation availability. Its predicted increments are bounded by $0.20\tanh(\cdot)$ and accumulated into a path correction, giving
\begin{equation}
 \hat p_h=\hat p_h^{\mathrm{base}}+m_M\sum_{j=1}^{h}0.20\tanh(z_j),\qquad h=1,\ldots,H.
 \label{eq:app-planner-correction}
\end{equation}
Here $\hat p_h\in\mathbb R^2$ is the predicted position, $z_j\in\mathbb R^2$ is the motion branch output, $m_M$ indicates available motion input, and $H=15$. The bound applies to each correction increment. Table~\ref{tab:planner-architecture} gives the dimensions.

\begin{table}[h]
  \centering\small
  \caption{Planner components. The motion branch augments the base with a smaller attention module; coordinate maps supply explicit spatial positions.}
  \label{tab:planner-architecture}
  \begin{tabularx}{\linewidth}{lYY}
    \toprule
    Component & Detection/segmentation base & Motion correction \\
    \midrule
    Task maps & $13\times32\times32$ & $8\times32\times32$ \\
    Encoder input with x/y maps & $15\times32\times32$ & $10\times32\times32$ \\
    Encoded representation & 64 tokens, width 256 & 64 tokens, width 192 \\
    Attention decoder & 3 layers, 8 heads & 2 layers, 6 heads \\
    Feed-forward width & 512 & 384 \\
    Attention dropout during fitting & 0.1 & 0.1 \\
    Correction increment & $0.15\tanh(\cdot)$ & $0.20\tanh(\cdot)$ \\
    Output horizon & \multicolumn{2}{l}{15 positions at 0.2-second intervals} \\
    \bottomrule
  \end{tabularx}
\end{table}

\subsection{Supervised losses}

We fit the base first, then freeze it while training the motion branch. The following losses specify the three-task fitting stage. Let $\mathcal S$ contain local-only, each cooperative single task, each pair, and all three tasks. Their unnormalized weights are respectively 0.1, 0.2 per single, 0.6 per pair, and 1.0; normalization gives weights $\omega_S$ summing to one. Predictions from two delay schedules are averaged for each condition before applying the losses.

For sample $b$, condition $S$, and future step $h$, let $\hat p_{bSh}$ be the prediction, $p_{bh}$ the recorded position, and $v_{bh}\in\{0,1\}$ its validity. Define $\phi(x)=x^2/2$ for $|x|<1$ and $\phi(x)=|x|-1/2$ otherwise, applied separately to x and y coordinates. With $w_h=1+(h-1)/(H-1)$ and $\Delta p_h=p_h-p_{h-1}$, the per-sample losses are
\begin{align}
 \ell^{\mathrm{traj}}_{bS}
 &=\frac{\sum_{h=1}^{H}v_{bh}w_h\sum_{a\in\{x,y\}}\phi(\hat p_{bSh,a}-p_{bh,a})}{\max(1,\sum_{h=1}^{H}v_{bh}w_h)},\\
 \ell^{\mathrm{inc}}_{bS}
 &=\frac{\sum_{h=2}^{H}v_{bh}v_{b,h-1}\sum_{a\in\{x,y\}}\phi(\Delta\hat p_{bSh,a}-\Delta p_{bh,a})}{\max(1,\sum_{h=2}^{H}v_{bh}v_{b,h-1})}.
 \label{eq:app-supervised-losses}
\end{align}
For minibatch size $n$, $L_{\mathrm{traj}}=\sum_S\omega_S n^{-1}\sum_b\ell^{\mathrm{traj}}_{bS}$, and $L_{\mathrm{inc}}$ uses the same average. These terms fit recorded positions and their successive changes.

Let $Q_{bS}=\max_{h:v_{bh}=1}q_{bSh}$ be the largest soft collision score along a predicted path, using the metric defined in Appendix~\ref{app:metrics}. If $I_S$ indexes the $k=\lceil0.35n\rceil$ largest scores for condition $S$, collision-tail training uses
\begin{equation}
 L_{\mathrm{tail}}=\sum_{S\in\mathcal S}\omega_S\frac1k\sum_{b\in I_S}Q_{bS}.
 \label{eq:app-tail-loss}
\end{equation}
This emphasizes the highest-scoring examples within each task condition. The loss penalizes geometric overlap along predicted paths.

For each of the nine single-to-pair or pair-to-all edges $S\subset S'$, let $E_{bS}$ be the sample ADE and let $\operatorname{sg}$ hold a value fixed during gradient calculation. Task-set consistency averages the following terms over samples and edges:
\begin{align}
 \ell_E(b,S,S')&=\frac{[E_{bS'}-\operatorname{sg}(E_{bS})+0.001]_+}{0.01},\\
 \ell_Q(b,S,S')&=\frac{[Q_{bS'}-\operatorname{sg}(Q_{bS})+0.0005]_+}{0.005},\\
 L_{\mathrm{set}}&=\frac1{18n}\sum_b\sum_{(S,S')}\bigl(\ell_E(b,S,S')+\ell_Q(b,S,S')\bigr).
 \label{eq:task-consistency}
\end{align}
Here $[x]_+=\max(0,x)$. Positive margins encourage adding task information to improve the path. For aligned all-task predictions $(E_b,Q_b)$ and predictions with motion shuffled between samples $(E_b^{\mathrm{sh}},Q_b^{\mathrm{sh}})$, the alignment term is
\begin{equation}
 L_{\mathrm{align}}=\frac1{2n}\sum_b\left(\frac{[E_b-\operatorname{sg}(E_b^{\mathrm{sh}})+0.001]_+}{0.01}+\frac{[Q_b-\operatorname{sg}(Q_b^{\mathrm{sh}})+0.0005]_+}{0.005}\right).
 \label{eq:app-alignment-loss}
\end{equation}
It encourages use of scene-specific motion information. The full three-task fitting loss is
\begin{equation}
 L_{\mathrm{planner}}=L_{\mathrm{traj}}+4L_{\mathrm{tail}}+0.1L_{\mathrm{inc}}+4L_{\mathrm{set}}+2L_{\mathrm{align}}.
 \label{eq:planner-loss}
\end{equation}
Training uses batch size 32, initial learning rate $10^{-4}$, weight decay $10^{-4}$, and gradient-norm clipping at 5. Appendix~\ref{app:planner-sensitivity} examines sensitivity to planner architecture and training supervision.

\subsection{Training inputs and replay metadata}

Detection and segmentation use pretrained DiscoNet experts. CMP is adapted with detector-derived histories and supervised future targets. Communication training and evaluation build histories from detector predictions and causal associations. The planner is trained before communication learning, and the same frozen planner evaluates all methods in the main comparison. All task models remain fixed during communication learning, and inference uses evaluation mode with dropout disabled.

  All methods in the main comparison use ego speed estimated from displacement between the current and next recorded positions divided by 0.2\,s, together with a coarse navigation command derived from the recorded route endpoint. Future ego positions and obstacle boxes otherwise enter supervised targets, post-prediction rewards, and metrics. Appendix~\ref{app:causal-speed} compares the methods using current and previous positions to estimate speed, with all model weights and other evaluation settings unchanged.
  
\subsection{Sensitivity to planner design}
\label{app:planner-sensitivity}

We examine whether the communication decisions learned by \rlname{} preserve their planning benefit under different ways of combining task information. We evaluate two alternative planners using the same frozen policy, without additional RL training or update-skipping rules.

  \paragraph{Initial trajectory.}
  The base receives a $32\times32$ grid containing one detection confidence map, eight segmentation probability maps, and four availability and age maps. Let $v$ denote ego speed, $c$ the navigation command, and $h\in\{1,\ldots,H\}$ the future step, with $H=15$ and 0.2\,s between steps. An anchor encoder uses three $3\times3$ convolutions with channel widths $(32,64,128)$ and strides $(1,2,2)$, each followed by eight-group normalization and SiLU, then global average pooling. A head with hidden width 256 combines these features with $v/20$ and the one-hot command to predict increments $a_h$. A separate encoder appends normalized $x/y$ coordinates and produces 64 spatial tokens of width 256. A speed- and command-conditioned query attends to these tokens through three Transformer decoder layers with eight heads, feed-forward width 512, and dropout 0.1 during fitting. A two-layer head predicts increments $b_{k,h}$ for three candidate paths:
  \begin{align}
   p_h^{\mathrm{anchor}} &= (0.2hv,0)+\sum_{j=1}^{h}0.5\tanh(a_j),\\
   p_h^{(k)} &= p_h^{\mathrm{anchor}}+\sum_{j=1}^{h}0.15\tanh(b_{k,j}),\qquad k\in\{1,2,3\}.
   \label{eq:alt-initial-paths}
  \end{align}
  A scoring network combines the query context, a 64-dimensional speed-and-command embedding, and all candidate coordinates. It uses hidden width 384, layer normalization, SiLU, and dropout 0.1 during fitting. The highest-scoring candidate defines $\hat p_h^{\mathrm{base}}=p_h^{(k^\star)}$, where $k^\star=\arg\max_k s_k$. The base remains in evaluation mode throughout fusion training and policy evaluation.

  \paragraph{Alternative planner 1: path-conditioned motion attention.}
  Separate spatial encoders process the three detection channels and ten segmentation channels, including their respective availability and age maps. Each appends normalized $x/y$ coordinates and applies four $3\times3$ convolutions of width 64, with strides $(1,2,2,1)$ and padding 1. Every convolution is followed by eight-group normalization and SiLU. The resulting $8\times8$ feature grids are concatenated and projected from 128 to 64 channels using a $1\times1$ convolution followed by SiLU. Let $C_i\in\mathbb R^{64}$ denote the resulting context at spatial location $i\in\{1,\ldots,64\}$, and $P_i\in\mathbb R^{64}$ its learned position embedding. For each future step, a query combines a learned time embedding $t_h$, the corresponding base-path position, speed, and a learned command embedding $e_c$. Four-head attention reads the scene context using $C+P$ as keys and $C$ as values:
  \begin{align}
   q_h^0 &= t_h+f_p(\hat p_h^{\mathrm{base}}/20)+f_v(v/20)+e_c,\\
   q_h &= \operatorname{LayerNorm}\!\left(q_h^0+\operatorname{MHA}_4(q_h^0,C+P,C)\right).
   \label{eq:alt-path-query}
  \end{align}
  Here $f_p:\mathbb R^2\rightarrow\mathbb R^{64}$ and $f_v:\mathbb R\rightarrow\mathbb R^{64}$ are learned affine maps. This attention module has no dropout. The time and position embeddings are initialized from a zero-mean Gaussian with standard deviation 0.01. The motion raster contains occupancy at one, two, and three seconds, $x/y$ displacements at one and three seconds, and confidence. Two bias-free $3\times3$ convolutions with stride 2, padding 1, width 64, and SiLU activations convert the eight-channel raster into 64 motion vectors $m_i\in\mathbb R^{64}$. No coordinates or normalization offsets are added to this value stream. Each path query selects motion information and produces a bounded correction:
  \begin{align}
   k_i &= W_km_i+P_i,\qquad
   \alpha_{hi}=\frac{\exp(q_h^\top k_i/\sqrt{64})}{\sum_{\ell=1}^{64}\exp(q_h^\top k_\ell/\sqrt{64})},\\
   \delta_h &= 0.20\tanh\!\left(W_o\sum_{i=1}^{64}\alpha_{hi}m_i\right),\qquad
   \hat p_h=\hat p_h^{\mathrm{base}}+\sum_{j=1}^{h}\delta_j.
   \label{eq:alt-motion-attention}
  \end{align}
  The projections $W_k\in\mathbb R^{64\times64}$ and $W_o\in\mathbb R^{2\times64}$ have no bias, and $W_o$ is initialized to zero. The 0.20\,m bound applies to each coordinate of a correction increment, rather than the complete path correction. Unavailable motion is represented by a zero raster, which produces exactly zero correction.

  \paragraph{Alternative planner 2: scene-conditioned motion values.}
  The second design additionally conditions the motion representation on detection-and-segmentation context at each spatial location. A channel-wise sigmoid gate scales each motion vector before computing both attention keys and trajectory corrections:
  \begin{align}
   \tilde m_i &= \sigma(C_i)\odot m_i,\qquad \tilde k_i=W_k\tilde m_i+P_i,\\
   \tilde\alpha_{hi} &= \frac{\exp(q_h^\top\tilde k_i/\sqrt{64})}{\sum_{\ell=1}^{64}\exp(q_h^\top\tilde k_\ell/\sqrt{64})},\\
   \hat p_h &= \hat p_h^{\mathrm{base}}+\sum_{j=1}^{h}0.20\tanh\!\left(W_o\sum_{i=1}^{64}\tilde\alpha_{ji}\tilde m_i\right).
   \label{eq:alt-gated-motion}
  \end{align}
  Here $\sigma$ denotes the sigmoid and $\odot$ elementwise multiplication. In the first design, scene context guides where each future step reads motion information. In the second, it also controls which motion channels contribute at each location. All other dimensions and correction bounds remain unchanged. Both designs preserve the base path when motion is unavailable.

  \paragraph{Training and checkpoint selection.}
  With the detection-and-segmentation base frozen, we train each motion-fusion module using the trajectory, collision-tail, and increment losses defined above in equations~\ref{eq:app-supervised-losses} and~\ref{eq:app-tail-loss}. The objective weights the task-input configurations equally and includes neither the task-set consistency loss nor the motion-alignment loss:
  \begin{equation}
   L_{\mathrm{alt}}=L_{\mathrm{traj}}+4L_{\mathrm{tail}}+0.1L_{\mathrm{inc}}.
   \label{eq:alt-planner-loss}
  \end{equation}
  Neither fusion module uses task-set consistency or shuffled-motion alignment losses. The retained base checkpoint was obtained during warm-up, before task-comparison losses became active. Training uses AdamW for 30 epochs, batch size 8, initial learning rate $10^{-4}$, cosine decay to $3\times10^{-6}$, weight decay $10^{-4}$, and gradient-norm clipping at 5. Collision-tail supervision uses the highest-scoring 35\% of samples within each task condition. Two cached delivery schedules are alternated across minibatches. Fusion parameters are fitted on training scenes, and checkpoints are selected by minimum all-on ADE on eight held-out training scenes, resolving ties in favor of the earlier epoch. The validation and test splits are excluded from fitting and checkpoint selection of these fusion modules and are unseen to the planner before it is frozen.

  \paragraph{Evaluation.} All reported results are on the official V2X-Sim test split. We use the same frozen \rlname{} checkpoint as in the main comparison, without policy
  retraining. Task models, ego-speed calculation, communication selections, and delivery settings remain unchanged. For each planner, retained gain uses that planner's own local-only and all-on references. Baseline comparisons use the same planner and identical evaluation protocol including calculation of speed and delivery settings.

  \begin{table}[h]
  \centering\small
  \caption{Frozen-policy transfer to two alternative planners on the V2X-Sim test set. Volume, retained gain, and predicted trajectory-overlap rate are percentages. The joint policy learned by \methodname{} transfers to both alternative planners without retraining, retaining more planning gain than all four external baselines at comparable or lower communication volume.}
  \label{tab:planner-sensitivity}
  \setlength{\tabcolsep}{4pt}
  \resizebox{0.8\linewidth}{!}{%
    \begin{tabular}{@{}lrrr@{\hspace{1em}}rrr@{\hspace{1em}}rrr@{}}
      \toprule
      & \multicolumn{3}{c}{Original planner}
      & \multicolumn{3}{c}{Alternative planner 1}
      & \multicolumn{3}{c}{Alternative planner 2} \\
      \cmidrule(lr){2-4}\cmidrule(lr){5-7}\cmidrule(l){8-10}
      Method & Volume $\downarrow$ & Gain $\uparrow$ & Overlap $\downarrow$
             & Volume $\downarrow$ & Gain $\uparrow$ & Overlap $\downarrow$
             & Volume $\downarrow$ & Gain $\uparrow$ & Overlap $\downarrow$ \\
      \midrule
      Where2comm      & 49.84 & 86.13 & 9.18 & 49.84 & 70.16 & 9.65 & 49.84 & 63.40 & 9.88 \\
      CooperTrim      & 86.83 & 92.39 & \textbf{7.88} & 86.83 & 86.05 & \textbf{7.88} & 86.83 & 82.32 & \textbf{7.88} \\
      When2com        & 56.42 & 67.00 & 11.18 & 56.42 & 69.61 & 10.00 & 56.42 & 58.09 & 9.76 \\
      Who2com         & \textbf{31.76} & 38.19 & 10.12 & \textbf{31.76} & 71.95 & 10.35 & \textbf{31.76} & 64.61 & 9.88 \\
      \midrule
      \rlname{}       & 32.88 & \textbf{93.12} & 8.59 & 32.88 & \textbf{94.62} & 8.47 & 32.88 & \textbf{92.87} & 8.47 \\
      \bottomrule
      
    \end{tabular}%
  }
\end{table}

  \paragraph{The learned sharing decisions transfer across planner designs.}
 Table~\ref{tab:planner-sensitivity} shows that the sharing decisions learned by joint RL generalize to alternative planners without retraining. The same frozen \rlname{} policy retains 93.12\% of the all-on planning gain with the original planner and 94.62\% and 92.87\% with the two alternatives, using only 32.88\% of all-on task-message bytes in every case. Across all three planners, \rlname{} retains more gain than all four baselines, at communication volumes comparable to Who2com and much lower than Where2comm, When2com, and CooperTrim. Thus, the advantage of learning what to share jointly across tasks extends beyond the planner used to train the policy.

\section{\rlname{} Specification}
\label{app:policy}

\begin{figure}[h]
  \centering
  \includegraphics[width=\linewidth]{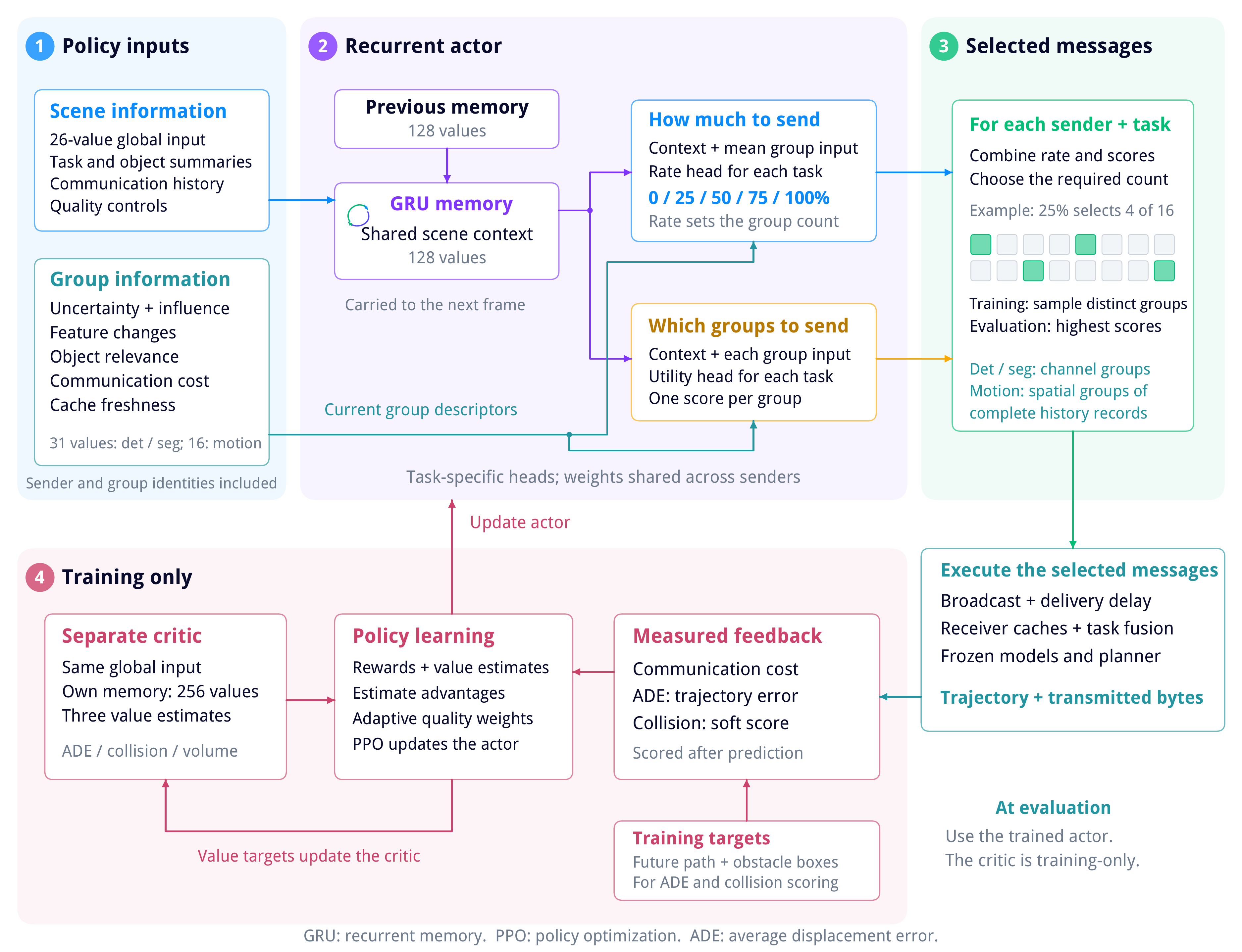}
  \caption{\rlname{} architecture and training. The global scene and communication state updates the recurrent memory. Group descriptors enter the decision branches directly: their sender-task mean conditions the rate choice, while each descriptor conditions its group's score. Each sender-task pair then selects the number of groups specified by its rate. Separate task heads share the same recurrent context and reuse their weights across senders. Training samples rates and distinct groups; evaluation chooses the highest-scoring rate and groups. The lower training block combines measured communication cost, trajectory error, and a soft collision score with value estimates from a separate critic to update the policy. Recorded future targets enter feedback calculation after prediction. The critic has its own memory and is used only during training. Group counts and network dimensions describe the evaluated implementation; the illustrated selection is an example.}
  \label{fig:rl-system}
\end{figure}

Figure~\ref{fig:rl-system} shows how the policy inputs, memory, and decision branches fit together, along with the training loop. The following sections detail the policy inputs, message contents, architecture, and optimization settings.

\subsection{Decisions and inputs}
\label{app:rl-scope}

At every 0.2-second frame, \rlname{} makes the communication decisions for the active peer senders and the three tasks. The evaluated scene contains planning agent $i$ and up to four peers. In the replay, the planning agent has ID zero; $\mathrm{id}(j)$ denotes the replay ID of peer $j$. Write $A$ for the number of active vehicles and $P=A-1$ for the number of peers. The same learned weights process every peer. Detection, segmentation, and motion each have their own rate and group-utility heads, connected through one recurrent context.

The complete actor input at frame $t$ comprises the global observation $o_t\in\mathbb R^{26}$, dense group descriptors $c_{t,j,s,g}\in\mathbb R^{31}$, motion group descriptors $m_{t,j,g}\in\mathbb R^{16}$, and the preceding recurrent state $h_{t-1}\in\mathbb R^{128}$. The global vector enters the GRU. A group descriptor is concatenated with the resulting context to score that group; the sender-task mean descriptor enters its rate head. Raw intermediate feature maps provide these descriptors and remain inputs to the perception pipeline.

The input layout contains several distinct kinds of quantity. \emph{Scene variables} describe predicted objects, task uncertainty, and current driving context. \emph{Communication-history variables} describe delivered information, pending deliveries, and recent transmissions. \emph{Identity and geometry encodings} identify senders and groups and locate senders relative to ego. \emph{Control parameters} comprise a fixed quality target and two adaptively updated constraint prices. A constant input supplies a bias. The indices below count all of these quantities while identifying the controls explicitly.

\subsection{Global observation: all 26 entries}
\label{app:rl-global}

Table~\ref{tab:inputs} gives the complete global vector in its implemented order. Let $U_{s,a}$ be the local decoder's mean normalized entropy for task $s$ and vehicle $a$. Entropy measures how spread out the predicted class probabilities are: a concentrated prediction has low uncertainty, while similar probabilities across classes have high uncertainty. Let $D_{s,j,g,d}$ be static dense descriptor $d$ in Table~\ref{tab:dense-inputs}, slots 12--21, numbered locally from one to ten. Global summaries of $D$ pool both dense tasks and all groups of peer senders. Uncertainty summaries of $U$ pool all active vehicles, including ego. Cache summaries pool both dense tasks and all peer groups after their receiver-wise aggregation. These pooling sets are fixed by the input definition. Here pooling means taking the specified mean or maximum over those entries. Throughout the input tables, $\operatorname{clip}(x,a,b)$ limits a value to the interval $[a,b]$. Normalization divides by a stated reference scale so that quantities with different units can enter the network together.

\begingroup
\small
\setlength{\tabcolsep}{4pt}
\begin{longtable}{rp{0.24\linewidth}p{0.63\linewidth}}
  \caption{Complete global observation. Entries 4--6 are controls and entry 26 is a constant; the remaining entries describe the scene or its communication history. All indices are one-based.}\label{tab:inputs}\\
  \toprule
  Index & Input & Definition \\
  \midrule
  \endfirsthead
  \multicolumn{3}{l}{\textit{Table~\ref{tab:inputs}, continued}}\\
  \toprule Index & Input & Definition \\ \midrule
  \endhead
  \bottomrule
  \endfoot
  1 & Active-vehicle count & $A/5$. \\
  2 & Scene progress & $t/(T-1)$, with $t=0,\ldots,84$ and $T=85$. \\
  3 & Previous volume & $v_{t-1}=B_{t-1}/B_{t-1}^{\mathrm{all}}$; initialized to 1. \\
  4 & Quality target & Fixed ADE-gain retention target $\alpha=0.90$. \\
  5 & Combined constraint price & $(\mu_E+\mu_C)/10$. \\
  6 & Repeated price encoding & Same value as entry 5; preserves the existing tensor layout. \\
  7 & Detection uncertainty, mean & Mean of $U_{\mathrm{det},a}$. \\
  8 & Detection uncertainty, maximum & Maximum of $U_{\mathrm{det},a}$. \\
  9 & Segmentation uncertainty, mean & Mean of $U_{\mathrm{seg},a}$. \\
  10 & Segmentation uncertainty, maximum & Maximum of $U_{\mathrm{seg},a}$. \\
  11 & Object confidence, mean & Mean projected track confidence, $D_{s,j,g,2}$. \\
  12 & Object confidence, maximum & Maximum projected track confidence. \\
  13 & Object speed & Maximum projected speed descriptor, $D_{s,j,g,4}$. \\
  14 & Object approach & Maximum projected approach descriptor, $D_{s,j,g,5}$. \\
  15 & Feature support & Mean support descriptor, $D_{s,j,g,7}$. \\
  16 & Occlusion proxy & Mean low-support uncertainty descriptor, $D_{s,j,g,8}$. \\
  17 & Semantic influence & Maximum semantic-influence descriptor, $D_{s,j,g,9}$. \\
  18 & Geometry influence & Maximum geometry-influence descriptor, $D_{s,j,g,10}$. \\
  19 & Receiver-cache validity & Mean fraction of receivers with a valid copy of a group. \\
  20 & Receiver-cache age & Mean of normalized mean-age descriptors, including their missing-copy value. \\
  21 & Ego speed & $\operatorname{clip}(v_{\mathrm{ego}}/20,0,2)$, with speed in m/s. \\
  22 & Command indicator 0 & One when the navigation command equals 0, otherwise zero. \\
  23 & Command indicator 1 & One when the navigation command equals 1, otherwise zero. \\
  24 & Command indicator 2 & One when the navigation command equals 2, otherwise zero. \\
  25 & Pending-delivery fraction & Pending dense receiver deliveries divided by $6A(A-1)$, clipped to $[0,1]$. \\
  26 & Constant bias & 1.0. \\
\end{longtable}
\endgroup

Scene progress specifies how far the replay has advanced. Vehicle locations enter through the separate relative-pose descriptors below. Navigation command and speed follow the convention in Appendix~\ref{app:planner}. The pending count counts queued receiver deliveries, including separate receiver copies of a broadcast; its denominator is a fixed normalization for two dense tasks and three delivery intervals. Serialized volume counts the broadcast once.

\subsection{Detection and segmentation inputs}
\label{app:rl-dense}

Table~\ref{tab:dense-inputs} specifies the dense descriptors. Let $F_{s,j}$ be the current sender feature tensor, with $C_s$ channels, height $H=32$, and width $W=32$. For group $g$, let $\bar r_g,\bar q_g,\bar c_g$ denote the midpoints of its row, column, and channel bounds. Detection uses $C_s=256$ and segmentation uses $C_s=512$. Each has 16 contiguous channel groups. The row and column encodings therefore both equal 0.5 in the channel policy, while the channel-center encoding distinguishes the groups.

\begingroup
\small
\setlength{\tabcolsep}{4pt}
\begin{longtable}{rp{0.24\linewidth}p{0.63\linewidth}}
  \caption{Complete detection and segmentation group descriptor. Each peer supplies 16 rows per task. Entries 4--9 and 26--31 encode cost, identity, or geometry; entry 10 is a control.}\label{tab:dense-inputs}\\
  \toprule Index & Input & Definition \\ \midrule
  \endfirsthead
  \multicolumn{3}{l}{\textit{Table~\ref{tab:dense-inputs}, continued}}\\
  \toprule Index & Input & Definition \\ \midrule
  \endhead
  \bottomrule
  \endfoot
  1 & Feature energy & Standardized mean absolute activation in the group. \\
  2 & Temporal change & Standardized mean absolute feature difference from the preceding frame. \\
  3 & Sender uncertainty & $U_{s,j}$; shared by the sender's groups for this task. \\
  4 & Relative group cost & Serialized bytes of a singleton group message divided by a full task message, including headers. \\
  5 & Sender encoding & $\mathrm{id}(j)/(A-1)$ for sender $j$. \\
  6 & Row encoding & $\bar r_g/H$. \\
  7 & Column encoding & $\bar q_g/W$. \\
  8 & Detection indicator & 1 for detection, 0 for segmentation. \\
  9 & Segmentation indicator & 1 for segmentation, 0 for detection. \\
  10 & Combined constraint price & $(\mu_E+\mu_C)/10$. \\
  11 & Previous volume & Same $v_{t-1}$ as global entry 3. \\
  12 & Group uncertainty & Spatial decoder entropy projected with the group's activation weights. \\
  13 & Object confidence & Projected confidence of locally predicted tracks. \\
  14 & Object proximity & Projected $1-\operatorname{clip}(d/60,0,1)$, for sender-relative object distance $d$ in meters. \\
  15 & Object speed & Projected $\operatorname{clip}(\|v\|/20,0,1)$ from consecutive track centers. \\
  16 & Object approach & Projected positive radial-approach proxy toward the sender, scaled by 20\,m/s. \\
  17 & Object footprint & Projected coarse footprint map from locally predicted track boxes. \\
  18 & Feature support & Projected mean absolute activation, normalized by its spatial maximum. \\
  19 & Occlusion proxy & Projected product of $(1-\text{support})$ and spatial entropy. \\
  20 & Semantic influence & Group mean of $|F\odot\nabla_F J_{\mathrm{sem}}|$, rescaled across the sender's groups. \\
  21 & Geometry influence & Group mean of $|F\odot\nabla_F J_{\mathrm{geo}}|$, rescaled across the sender's groups. \\
  22 & Valid-copy fraction & Number of other active receivers with a valid copy, divided by $A-1$. \\
  23 & Mean copy age & Mean source age over valid receiver copies, divided by 6; 1 when no copy is valid. \\
  24 & Maximum copy age & Maximum source age over valid receiver copies, divided by 6; 0 when no copy is valid. \\
  25 & Time since selection & Normalized selection-age counter described below; starts at 1. \\
  26 & Relative sender $x$ & Sender position in ego's current frame, $x/80$, clipped to $[-1,1]$. \\
  27 & Relative sender $y$ & Corresponding $y/80$, clipped to $[-1,1]$. \\
  28 & Relative sender distance & Distance to ego divided by 80\,m, clipped to $[0,1]$. \\
  29 & Relative heading, sine & $\sin(\psi_j-\psi_i)$. \\
  30 & Relative heading, cosine & $\cos(\psi_j-\psi_i)$. \\
  31 & Channel-center encoding & $2\bar c_g/C_s-1$. \\
\end{longtable}
\endgroup

\paragraph{Energy, change, and uncertainty.}
Energy is the mean of $|F_{s,j}|$ over the group's channels and positions. Temporal change replaces it with $|F_{s,j,t}-F_{s,j,t-1}|$ and is zero on the first frame. For each task, standardization uses a scalar mean and population standard deviation over \emph{all active senders and groups}, including ego: $(x-\bar x)/\max(\operatorname{std}(x),10^{-6})$. The sender uncertainty $U_{s,j}$ averages predictive entropy over all spatial positions and, for detection, anchors, then divides by the logarithm of the number of classes. Anchors are reference boxes used by the detector to make box predictions at each location. Group uncertainty retains the spatial entropy map before projection. Detection entropy is averaged over anchors at each position; segmentation entropy is computed over its class probabilities. Bilinear interpolation aligns these maps to the feature resolution.

\paragraph{Spatial descriptor projection.}
For any spatial descriptor $z(x,y)$, define
\begin{equation}
  w_g(x,y)=\frac{1}{|g|}\sum_{c\in g}|F_{c,x,y}|,\qquad
  z_g=\frac{\sum_{x,y}w_g(x,y)z(x,y)}
              {\max(\sum_{x,y}w_g(x,y),10^{-6})}.
  \label{eq:projection}
\end{equation}
This supplies entries 12--19. Each channel group’s activation pattern determines its descriptor over the shared spatial grid. The spatial-selection variant restricts the projection to each spatial group.

Object maps use the \emph{local-only} detector-derived tracks, keeping their construction independent of the communication action. Track centers are transformed into the sender frame and rasterized on a $32\times32$ grid over $[-40,40)$\,m in each axis. Confidence, proximity, speed, and approach are averaged when several centers occupy one cell; other cells are zero. Velocity comes from consecutive observed global centers divided by 0.2\,s, then rotated into the sender frame. Missing consecutive observations give zero speed and approach. For local center $p$ and this velocity $v$, the approach proxy is $\operatorname{clip}(-p^\top v/[20\max(\|p\|,10^{-6})],0,1)$. It uses object velocity expressed in sender axes. The footprint is a coarse axis-aligned patch around each center, with grid radii obtained by rounding up the predicted box dimensions divided by 5. Feature support is mean absolute activation over channels divided by its spatial maximum, with denominator floor $10^{-6}$. The occlusion descriptor is the low-support uncertainty proxy defined in the table.

\paragraph{Decoder influence estimates.}
The two influence entries use first-order feature-gradient products~\citep{molchanov2017pruning}. For detection, $J_{\mathrm{sem}}$ is mean maximum foreground probability and $J_{\mathrm{geo}}$ is mean squared localization output. For segmentation, $J_{\mathrm{sem}}$ is mean maximum non-background probability and $J_{\mathrm{geo}}$ is the sum of mean absolute horizontal and vertical differences in class probabilities. Two gradient calculations obtain $\nabla_F J_{\mathrm{sem}}$ and $\nabla_F J_{\mathrm{geo}}$ from a detached copy of the feature tensor. Each group's mean absolute gradient product is rescaled as $(x_g-\min_g x_g)/\max(\max_g x_g-\min_g x_g,10^{-6})$ within its sender and task. These are first-order removal estimates. Decoder weights stay fixed; the resulting scalar descriptors are detached before policy optimization.

The gradient measures how the chosen decoder statistic changes with its input. Multiplying by the feature value estimates the effect of removing that value. Detaching the resulting descriptor treats it as a fixed input during the policy's gradient update.

For each dense task and frame, computing these entries requires one local decoder forward pass and two input-gradient calculations, with agents processed together. Scene caches reuse the resulting descriptors during repeated replay.

\paragraph{Cache freshness and selection history.}
Receiver-cache ages use the feature's generation time and exclude the sender's own local copy. Entries 22--24 summarize the other receivers after pending messages have been delivered at the current frame. Valid copies can have source ages up to five frames. The different empty-cache defaults for mean and maximum age are accompanied by the zero valid-copy fraction.

The selection-age counter records outgoing decisions separately. It is initialized to 1. After each action, every counter increases by $1/6$, capped at 1, and selected groups are reset to zero. Thus the next decision sees zero for a group selected at the preceding decision, $1/6$ after one subsequently missed refresh, and so on. Motion uses the same counter rule. Delivery delay can leave a recently selected group's receiver copy old or missing.

\subsection{Motion: all 16 group entries}
\label{app:rl-motion}

Motion candidates come from the policy-controlled detection and tracking branch, so earlier dense communication decisions can change their contents. Predicted objects between 3 and 60\,m from ego are associated across sources. Their current centers define 16 groups on a $4\times4$ ego-frame grid over $[-40,40)$\,m; positions outside the grid are assigned to its nearest edge group. A group contains every valid history from that sender assigned to it. Table~\ref{tab:motion-inputs} gives the full descriptor. Empty groups remain in the action space with zero object statistics.

\begingroup
\small
\setlength{\tabcolsep}{4pt}
\begin{longtable}{rp{0.24\linewidth}p{0.63\linewidth}}
  \caption{Complete motion group descriptor. Object quantities use detector-derived histories before the selected peer-history delay is applied.}\label{tab:motion-inputs}\\
  \toprule Index & Input & Definition \\ \midrule
  \endfirsthead
  \multicolumn{3}{l}{\textit{Table~\ref{tab:motion-inputs}, continued}}\\
  \toprule Index & Input & Definition \\ \midrule
  \endhead
  \bottomrule
  \endfoot
  1 & Grid row & $(r-1.5)/1.5$, where $r\in\{0,1,2,3\}$. \\
  2 & Grid column & $(q-1.5)/1.5$, where $q\in\{0,1,2,3\}$. \\
  3 & Sender encoding & $\mathrm{id}(j)/4$. \\
  4 & Scene progress & $t/84$. \\
  5 & Object count & $\min(n_g/16,1)$ for the sender's valid records in group $g$. \\
  6 & Sender-object fraction & $n_g/\max(n_j,1)$, where $n_j$ is the sender's total valid-record count. \\
  7 & Mean object distance & Mean current center distance to ego divided by 60\,m. \\
  8 & Minimum object distance & Minimum current center distance to ego divided by 60\,m. \\
  9 & Mean object speed & Mean latest history speed divided by 20\,m/s, clipped to $[0,1]$. \\
  10 & Full-history validity & Mean validity over all 10 history entries and records in the group. \\
  11 & Source-to-object distance & Mean norm of the first two metadata fields, clipped to $[0,2]$ and divided by 2. Those fields already have a 40\,m scale. \\
  12 & Previous selection & Binary flag indicating whether this sender-group was selected at the preceding frame. \\
  13 & Time since selection & Same normalized counter as dense entry 25. \\
  14 & Velocity-change proxy & Mean $\|v_j-v_{j-1}\|$ over valid consecutive history pairs, divided by 10 and clipped to $[0,1]$. \\
  15 & History approach proxy & Mean clipped positive radial approach from each record's latest object-relative position and velocity, divided by 20. \\
  16 & Recent-history validity & Mean validity over the last four history entries and records. \\
\end{longtable}
\endgroup

Motion entry 14 uses velocity differences per history step. Entry 15 applies the radial expression above to the \emph{object-relative history coordinates} defined in Table~\ref{tab:motion-record}; its reference differs from the sender-relative dense approach map. These entries are numerical history descriptors. For entries 7--11 and 14--16, an empty group receives zero. Group identity, sender identity, progress, and selection history remain defined.

\subsection{Shared messages and their contents}
\label{app:rl-payload}

The communication action selects task data summarized in Table~\ref{tab:policy-payload}. A dense group is a contiguous block of channels over the full map. A motion group selects complete object histories and their metadata. Its number of records varies with the scene. The detector feature message is counted once; the resulting detections also support the construction of motion histories. The motion predictor produces the planner's $8\times32\times32$ raster after history selection.

\begin{table}[h]
  \centering\small
  \caption{Task data selected by \rlname{}. Dense values are FP32; motion histories and source metadata have FP16 payload accounting. FP32 and FP16 use 32 and 16 bits per numerical value.}
  \label{tab:policy-payload}
  \begin{tabularx}{\linewidth}{lYY}
    \toprule
    Task & Full sender representation & One selected group \\
    \midrule
    Detection & $256\times32\times32$ feature map & $16\times32\times32$ values \\
    Segmentation & $512\times32\times32$ feature map & $32\times32\times32$ values \\
    Motion & Variable number of $10\times11$ histories and six-field metadata & All records assigned to one of 16 spatial regions, retaining every history field \\
    \bottomrule
  \end{tabularx}
\end{table}

Table~\ref{tab:motion-record} spells out the motion fields. Histories contain 10 sampled observations at 0.2-second spacing, expressed relative to the associated object's current reference center and heading. Adjacent valid positions give velocity by division by 0.2\,s. Unobserved entries are zero-filled, with a validity field and a last-observation-age field. Six source metadata values accompany each history: source-to-reference $x/40$ and $y/40$ in object axes; sine and cosine of source heading relative to object heading; an ego-source indicator; and mean history validity. Local histories remain available to CMP alongside the chosen peer records.

\begin{table}[h]
  \centering\small
  \caption{Fields in each observation of a selected motion history. $j=0,\ldots,9$ is the history position; $j_*$ is its most recent valid position. Coordinates and sizes come from predicted tracks.}
  \label{tab:motion-record}
  \begin{tabularx}{\linewidth}{rlY}
    \toprule
    Field & Quantity & Encoding \\
    \midrule
    1--2 & Position & Object-relative $x,y$ in meters. \\
    3--4 & Velocity & Object-axis $v_x,v_y$ in m/s from adjacent valid observations; zero when a pair is unavailable. \\
    5--6 & Box dimensions & First predicted box dimension divided by 10, second divided by 5. \\
    7--8 & Heading & Sine and cosine of observation heading relative to reference heading. \\
    9 & Validity & One for an observed track state, zero otherwise. \\
    10 & History time & $-1+j/9$ for an observed state; zero for a missing state. \\
    11 & Last-observation age & $(9-j_*)/9$ repeated over the history; zero if no observation exists. \\
    \bottomrule
  \end{tabularx}
\end{table}

For a nonempty dense selection of $k$ equal channel groups, serialized bytes are $44+2k+4k(C_s/16)HW$. The archived motion counter assigns $12+244n$ bytes to a nonempty selection of $n$ records; Appendix~\ref{app:protocol} distinguishes this accounting convention from the model-input dimensions. Empty selections cost zero. A motion rate of 25\% selects four spatial regions; its byte fraction depends on their record counts. Averaging rates across senders and frames also produces percentages between the available choices.

Policy input descriptors are computed summaries used by the joint controller. The reported task-message bytes cover the selected representations above under the controller-state and alignment-metadata convention in Appendix~\ref{app:protocol}. Sender, task, and group index tensors route descriptor rows to their heads and message masks. The planning agent selects the groups for each peer and task; each peer then broadcasts its selected groups. Appendix~\ref{app:controller-overhead} describes the control messages and their cost. Destination choice and task-model execution are fixed by this protocol. A zero rate suppresses the corresponding outgoing task message.

\subsection{Policy architecture}
\label{app:rl-networks}

The actor first updates $h_t=\operatorname{GRU}(o_t,h_{t-1})$~\citep{cho2014gru}. For a dense group, the utility head receives the 159-value concatenation $[h_t;c_{t,j,s,g}]$. The corresponding rate head receives $[h_t;\frac1{16}\sum_g c_{t,j,s,g}]$. Motion uses the same 128-value context with its 16-value group descriptor, giving 144 input values. Every utility and rate head has two 128-unit fully connected layers with tanh activations and a linear output. Each utility output is a scalar; each rate output contains five logits. Table~\ref{tab:policy-networks} identifies the shared and separate learned components. Logits are raw numerical scores; exponentiating and normalizing them produces the probabilities used to sample a decision.

\begin{table}[h]
  \centering\small
  \caption{Learned components of \rlname{} and its critic. Parameter counts include biases. The inference actor has 280,338 parameters in total.}
  \label{tab:policy-networks}
  \begin{tabularx}{\linewidth}{lYr}
    \toprule
    Component & Architecture and sharing & Parameters \\
    \midrule
    Context and dense heads & One $26\rightarrow128$ GRU; separate detection and segmentation utility/rate heads, each shared across senders and groups & 209,420 \\
    Motion heads & Utility and rate heads using the shared context; shared across senders and groups & 70,918 \\
    Critic & Separate $26\rightarrow256$ GRU, with three linear scalar value heads & 218,883 \\
    \bottomrule
  \end{tabularx}
\end{table}

For $P$ peers, dense utility logits have $32P$ entries and dense rate logits have shape $2\times P\times5$. Motion utility logits have $16P$ entries and motion rate logits have shape $P\times5$. At the maximum roster, this is 192 group scores and 12 five-way rate decisions. Detection and segmentation candidate rows for ego are removed before scoring. Motion candidates are constructed for peers directly. Numeric sender encodings accompany the rows; there is one set of head weights per task shared across senders.

The rate ladder and ordered without-replacement group distribution are given in Equations~\ref{eq:rates} and \ref{eq:groups}. The action comprises the rate and ordered group selection for every peer-task pair. Its log probability is the sum of all rate log probabilities and conditional group log probabilities. The likelihood therefore describes the complete sampled joint action used in PPO. All five rates are available. The configured dense volume cap is 1.0 of all-on, so the selected dense action is retained. Motion uses the same five rates over its 16 spatial groups.

A selected set of $k$ groups has $k!$ possible sampling orders. These orders produce the same message, although their probabilities can differ. PPO uses the probability of the sampled order; the probability of an unordered set would instead sum over its orders. Sequential sampling makes the action likelihood tractable.

During training, a categorical distribution samples each rate, followed by categorical group draws with previously selected groups removed from the support, meaning the remaining eligible choices. A zero rate has an empty group sequence. During evaluation, argmax chooses the rate and repeated argmax over the remaining scores chooses the highest-scoring groups. Equal scores follow the stable candidate order. Separate frames may select the same group again. The rule controller in Section~\ref{sec:rules} subsequently refines these decisions where a retained rule applies; the RL specifications here describe its underlying policy.

\subsection{Memory and rollout}
\label{app:rl-rollout}

The actor's 128-value recurrent state summarizes preceding \emph{global} observations. Group descriptors enter the heads at the current step, and their aggregate summaries can also influence future recurrent context through $o_t$. The runtime additionally retains the previous dense feature tensor for change scores, per-group selection ages, pending packets, receiver caches, and detector-derived track histories. Motion entry 16 summarizes four history observations. The rule controller's three preceding segment summaries are separate from the RL observation layout.

At each scene boundary, actor and critic recurrent states are reset to zero, receiver caches and queues are empty, previous feature tensors are absent, previous motion selections are false, selection ages start at 1, and previous volume starts at 1. The actor recurrent vector itself occupies 512 bytes in FP32. The training-only critic vector has 256 values and occupies 1,024 bytes. These sizes describe recurrent vectors; perception features and communication caches are separate runtime storage.

A training rollout follows this order at every frame:
\begin{enumerate}
  \item Prepare each vehicle's current local dense features. Deliver queued packets and reconstruct the receiver information valid at this frame.
  \item Run local-only, all-on, and policy-controlled dense prediction. Update each branch's detector-derived trackers from its own detection outputs and construct the current object-history records.
  \item Build the global observation and dense group descriptors from current causal inputs, cache contents, and previous transmissions. Update the actor GRU once and choose the dense rates and groups.
  \item Build the motion descriptors from the policy branch's prepared tracks. The motion heads use the same updated GRU context to choose motion rates and spatial groups.
  \item Queue the selected dense broadcasts and record their bytes. Current dense predictions were computed before these new transmissions. Apply motion history selection, its configured history delay, and valid prediction reuse, then construct the motion raster.
  \item Run the frozen planner on each branch. Compute trajectory and obstacle scores from its output, record the policy rewards and likelihoods, and update previous-feature, previous-volume, and selection-age state.
\end{enumerate}

Thus an outgoing dense selection can change later received features, later detections and associations, and later motion input. Motion selection acts on the records already prepared for the current decision. The motion branch reuses eligible preceding predictions for up to five frames and advances their predicted positions with age, as specified in Appendix~\ref{app:protocol}. Each branch maintains its own state throughout the scene.

\subsection{Rewards and optimization}
\label{app:rl-optimization}

The three frame rewards in Equation~\ref{eq:rewards} are negative exact communication fraction, negative ADE divided by 10, and negative mean soft collision score. The communication denominator is the same-frame all-on branch's dense and motion bytes. The previous-volume input uses this same ratio. The normalized cost therefore includes the current reference motion record count. This reference and the controller summaries follow the common evaluation-state convention in Appendix~\ref{app:protocol}.

Table~\ref{tab:rl-controls} separates control quantities from observations and learned network weights. The policy's selected rates and groups are its decision variables. The quality target, price update, and optimizer settings govern how those decisions are learned.

\begin{table}[h]
  \centering\small
  \caption{Control quantities used by the \rlname{} implementation. The adaptive prices are numerical constraint updates.}
  \label{tab:rl-controls}
  \begin{tabularx}{\linewidth}{lYY}
    \toprule
    Quantity & Value or update & Use \\
    \midrule
    Retention target $\alpha$ & Fixed at 0.90 & Global entry 4 and scene ADE limit \\
    Collision allowance $\Delta_C$ & Fixed at 0.01 & Scene collision-rate limit \\
    Prices $\mu_E,\mu_C$ & Start at 5 each; nonnegative updates with step 0.1 & Separate advantage weights; their sum divided by 10 is an actor input \\
    Rate choices & $0,0.25,0.5,0.75,1$ & Learned categorical decision per peer and task \\
    Maximum dense task rates & 1.0 for each task & All rate categories remain available \\
    Dense volume cap & 1.0 & Allows the full dense selection \\
    Communication-advantage weight & 1.0 & Weight of the realized byte-cost advantage \\
    Expected-volume coefficient & 0.0 & The additional expected-rate regularizer has zero weight \\
    Bias input & Constant 1.0 & Final global entry \\
    \bottomrule
  \end{tabularx}
\end{table}

For scenes with a positive local-only to all-on ADE improvement, the 90\% retention target in Equation~\ref{eq:objective} gives
\begin{equation}
 E_{\mathrm{lim}}=E_L-\alpha(E_L-E_A),
 \qquad C_{\mathrm{lim}}=C_A+\Delta_C.
 \label{eq:rl-limits}
\end{equation}
After collecting the scene, the implementation updates the prices using the scene's measured ADE $E$ and binary trajectory-level collision rate $C$:
\begin{equation}
 \mu_E\leftarrow[\mu_E+0.1(E-E_{\mathrm{lim}})]_+,\qquad
 \mu_C\leftarrow[\mu_C+0.1(C-C_{\mathrm{lim}})]_+.
 \label{eq:rl-prices}
\end{equation}
These updated prices weight the ensuing policy update. The recorded actor observations retain the prices present when their actions were collected. The critic's collision reward uses the mean soft score over valid horizon positions, while the price update uses the reported trajectory-level event. Both are defined in Appendix~\ref{app:metrics}. Reporting across experiments uses the common numerical references in Section~\ref{sec:metrics}.

For component $j\in\{V,E,C\}$, write $V_t^j$ for its recurrent critic output. Generalized advantage estimation~\citep{schulman2016gae} computes
\begin{equation}
 \delta_t^j=r_t^j+\gamma V_{t+1}^j-V_t^j,\qquad
 A_t^j=\delta_t^j+\gamma\lambda A_{t+1}^j,\qquad
 R_t^j=A_t^j+V_t^j.
 \label{eq:rl-gae}
\end{equation}
Here $\delta_t^j$ is the one-step prediction error, $\gamma$ discounts later rewards, and $\lambda$ controls how strongly later prediction errors enter the current advantage. $R_t^j$ is the target used to train the critic. The scene ends with $V_T^j=A_T^j=0$. We combine advantages as in Equation~\ref{eq:advantage}, then subtract their rollout mean and divide by the population standard deviation with floor $10^{-6}$ to obtain $\widehat A_t$.

If $r_t(\theta)=\exp(\log\pi_\theta(a_t)-\log\pi_{\mathrm{old}}(a_t))$, the minimized actor loss is
\begin{equation}
 L_{\mathrm{actor}}=-\frac1T\sum_t\left[
 \min\!\left(r_t(\theta)\widehat A_t,
 \operatorname{clip}(r_t(\theta),1-\varepsilon,1+\varepsilon)\widehat A_t\right)
 +\beta\mathcal H_t\right].
 \label{eq:ppo}
\end{equation}
The entropy $\mathcal H_t$ sums the rate-category entropy and each conditional without-replacement group entropy over all peer-task pairs. The selected setting uses this full sum to encourage exploration during training. The probability ratio $r_t(\theta)$ compares the updated policy with the policy that collected the action; clipping limits the incentive for a large change in one update. The critic minimizes $\frac{0.5}{T}\sum_t\sum_{j\in\{V,E,C\}}(V_t^j-R_t^j)^2$. These are PPO actor and regression-critic updates~\citep{schulman2017ppo}, with adaptive planning weights following the constrained-optimization interpretation~\citep{stooke2020pid}.

Each update collects one complete 85-frame scene, sampled with replacement from the 79 training scenes. This gives 85 joint transitions: each frame's action includes all senders and tasks. Five optimization passes reuse this batch with fixed returns, advantages, old likelihoods, and stored pre-action recurrent states. A complete scene retains delivery, tracking, and cache effects while bounding rollout storage. Advantage normalization, PPO clipping, entropy regularization, and gradient clipping control updates. Table~\ref{tab:training} gives the settings.

Recurrent states are carried forward during collection and detached between frames. Optimization recomputes one recurrent step from each stored pre-action state, bounding the gradient graph. Advantages incorporate later rewards; GRU gradients cover one recurrent step. The critic estimates three values from the global observation $o_t$ and its own recurrent state, keeping value estimation compact; it receives no detailed group descriptors. One optimizer covers the shared actor and all task heads; another updates the critic.

\begin{table}[h]
  \centering\small
  \caption{Optimization and scheduled validation settings of the selected \rlname{} training implementation.}
  \label{tab:training}
  \begin{tabularx}{\linewidth}{lY}
    \toprule
    Setting & Value \\
    \midrule
    Optimizers & Adam for actor and critic, separate optimizer states \\
    Learning rate & Constant $3\times10^{-4}$ for both \\
    Adam moments and numerical constant & $(0.9,0.999)$; $\epsilon=10^{-8}$ \\
    Weight decay / AMSGrad & 0 / disabled \\
    Gradient norm clipping & 10, separately for actor and critic \\
    Discount $\gamma$ / GAE $\lambda$ & 0.99 / 0.95 \\
    PPO ratio clipping $\varepsilon$ & 0.10 \\
    PPO passes / transition batch & 5 / one full 85-frame scene \\
    Entropy coefficient $\beta$ / mode & 0.01 / full conditional-entropy sum \\
    Value-loss coefficient & 0.5 across the sum of three mean-squared losses \\
    Training scenes / validation scenes & 79 / 10, disjoint scene sets \\
    Maximum scheduled updates & 500 \\
    First scheduled RL validation & Update 50 \\
    RL validation interval & Every 5 updates thereafter, complete scenes \\
    RL early-stopping patience & 10 validations without a qualifying score improvement \\
    Minimum score improvement & 0.001 \\
    Arithmetic & FP32; TF32 and cuDNN benchmarking disabled; deterministic algorithms enabled \\
    \bottomrule
  \end{tabularx}
\end{table}

\subsection{Initialization and evaluation}
\label{app:rl-evaluation}

The joint actor, motion heads, and critic start from fresh archived initializations. Perception models, CMP, and the trajectory planner retain their pretrained weights throughout RL. The planner loader sets evaluation mode, and the training entry point checks that its dropout modules remain in that mode. Local decoder gradients used for the influence descriptors change the input-gradient calculation while leaving decoder parameters fixed. The neural policy and critic have the learned components listed in Table~\ref{tab:policy-networks}.

We use planning quality and communication volume on the validation scenes to select the policy checkpoint manually based on the better quality-volume tradeoff. We then freeze its weights and constraint prices and evaluate it on the separate unseen test set using deterministic rate and group choices.
  
The controller's object descriptors and motion records are derived from predicted detections associated over time. Apart from the ego-speed and route- command conventions described in Appendix~\ref{app:planner}, recorded future trajectories and obstacle boxes are used only as supervision targets or to compute rewards and metrics after prediction. At inference, the frozen task models produce the inputs used to compute descriptors, and the recurrent policy selects the messages to transmit. The critic is used only during training.
  
Two forms of stored information have separate roles. Static descriptor caches and lossless validation encoder caches avoid repeated frozen computation; the selected training campaign runs its dense encoders live and reads its precomputed local descriptors. Cache manifests identify scenes, model weights, and source versions, and live-versus-cached checks establish input parity. Receiver communication caches, queues, policy-fused detections, policy tracks, and motion predictions evolve under the current actions and are recomputed through the rollout. Their contents determine which earlier messages can still contribute to planning.

\section{Communication and Evaluation Protocol}
\label{app:protocol}

\subsection{Delivery, caches, and task dependencies}

Each peer's selected detection or segmentation groups form one broadcast per task and frame. Other active receivers maintain independent copies with source timestamps and poses; the ego sends no dense broadcast in the RL protocol. A copy's source age is the current frame minus its generation frame. Its cache lifetime is five frames, including time spent awaiting delivery. Fusion aligns available peer features with the receiver's local features.

For frame period $\Delta=200$\,ms and delay $d\in[0,300)$\,ms, delivery occurs at
\begin{equation}
 t_{\mathrm{arrival}}=t_{\mathrm{send}}+1+\lfloor d/\Delta\rfloor.
 \label{eq:arrival}
\end{equation}
The seeded schedule depends on scene, sender, receiver, and send frame. The order of operations makes even a zero-delay detection or segmentation message usable only at the next frame. Accounting for delayed evidence is also central to latency-aware cooperative perception~\citep{lei2022syncnet,xu2022v2xvit,yang2023how2comm}. The planning agent (agent~$i$) receives sender summaries and receiver cache reports, tracks pending deliveries from the known schedule, and broadcasts one control packet specifying which groups each peer should send for each task.

AB3DMOT associates detector outputs over time~\citep{weng2020ab3dmot}, using detector confidence threshold 0.01 and a 4\,m association gate. Motion selection retains all fields of each chosen object's 10-step history. The delay approximation masks the newest two peer observations, corresponding to 400\,ms, while keeping the prepared track's current geometry and source alignment. Forecasts can be reused for five frames, advancing their future positions with age. Each method's delivered detection information determines its subsequent tracks and motion inputs.

\subsection{Byte accounting and units}

For a nonempty dense selection of $k$ channel groups, the serializer uses a 44-byte header, a 2-byte index per group, and FP32 feature values:
\begin{equation}
 B_{s}(k)=44+2k+4k(C_s/16)\,32^2,\qquad k>0.
 \label{eq:app-dense-bytes}
\end{equation}
Here $C_D=256$ for detection and $C_S=512$ for segmentation; $B_s(0)=0$. Thus a segmentation group carries twice as many feature values as a detection group. Shared detection features are counted once, with selected motion records accounted separately.

For a sender broadcasting $n>0$ motion records, the RL reward and reported communication volumes use $12+244n$ bytes, including one 12-byte header per broadcast. Empty selections cost zero. The same rule applies to all-on.
  
With $K$ evaluated frames, communication volume is $100\sum_tB_t/\sum_tB_t^{\mathrm{all}}$. The denominator is the fixed all-on reference shared by the main tables and delay diagnostics. Mean aggregate rate at 5\,Hz is $8\cdot5\sum_tB_t/(10^6K)$ Mbps, summed across tasks and transmitting agents. Broadcasts count once; each executed directed response counts separately. Consequently, a multi-round method can exceed the single-broadcast all-on reference.

\subsection{Planning metrics}
\label{app:metrics}

The complete official V2X-Sim test set contains 10 scenes and yields 850 valid three-second planning windows. ADE averages Euclidean distance between predicted and recorded future positions over valid steps. For predicted center $\hat p_h$ and obstacle $b$ with center $p_{bh}$, heading $\psi_{bh}$, length $l_{bh}$, and width $w_{bh}$, write $(x_{bh},y_{bh})=R(-\psi_{bh})(\hat p_h-p_{bh})$. The implemented overlap check is
\begin{equation}
 |x_{bh}|\leq l_{bh}/2+2.3,\qquad |y_{bh}|\leq w_{bh}/2+1.0.
 \label{eq:collision}
\end{equation}
It expands each obstacle by fixed ego half-length 2.3\,m and half-width 1.0\,m in the obstacle's axes. The soft score is
\begin{equation}
 q_h=\max_{b\,\mathrm{valid}}\sigma\!\left(\frac{\min(l_{bh}/2+2.3-|x_{bh}|,\;w_{bh}/2+1.0-|y_{bh}|)}{0.25}\right),\qquad \sigma(z)=\frac1{1+e^{-z}}.
 \label{eq:app-soft-score}
\end{equation}
The score is zero when no obstacle is valid. Its mean over valid steps supplies the RL collision reward; a trajectory is flagged if any valid step has $q_h\geq0.5$. Collision rate is the fraction of flagged trajectories. Planner tail losses use the maximum score along each trajectory.

All methods use the same open-loop collision check on V2X-Sim. In the closed-loop CARLA evaluation, we count episodes in which the simulator records a collision (Appendix~\ref{app:closed-loop}).

\subsection{Individual task metrics}

Detection AP@0.5 is bird's-eye-view average precision: the evaluator matches planar box polygons at intersection-over-union 0.5. Segmentation mIoU averages semantic-class IoUs under the valid-pixel mask, excluding the unlabeled class. Native motion evaluation associates forecasts with eligible annotated targets within 4\,m only after inference. For target $i$, mode $k$, valid future steps $\mathcal H_i$, and last valid step $h_i^*$,
\begin{equation}
 \mathrm{minADE}_i=\min_k\frac1{|\mathcal H_i|}\sum_{h\in\mathcal H_i}\|\hat p_{ikh}-p_{ih}\|_2,\qquad
 \mathrm{minFDE}_i=\min_k\|\hat p_{ik h_i^*}-p_{i h_i^*}\|_2.
 \label{eq:app-motion-errors}
\end{equation}
Each minimum evaluates an entire predicted mode under its own criterion. The two metrics may select different predicted modes. Planning ADE and collision rate evaluate the planner’s single output trajectory.

Coverage is the number of matched forecasts divided by the number of eligible targets. Different sharing policies can cover different targets, making matched-only motion errors insufficient for comparing all targets. The coverage-aware diagnostic assigns a 10\,m penalty to each missing forecast:
\begin{equation}
 E_{\mathrm{cov}}=\frac{\sum_{i\in\mathrm{matched}}\mathrm{minADE}_i+10N_{\mathrm{missing}}}{N_{\mathrm{eligible}}}.
 \label{eq:app-coverage}
\end{equation}

Coverage-aware motion error is 9.692\,m for local-only, 8.990\,m for \rlname{}, and 8.667\,m for all-on.

\subsection{Controller placement and communication overhead}
  \label{app:controller-overhead}

The joint controller runs on the planning vehicle (agent~$i$). At each frame, each peer reports its pose, detection and segmentation group summaries (energy, change, estimated influence, and uncertainty), and detector-derived track state and history. Each peer also reports which dense groups it holds from each sender, their generation frames, and its received-packet count. Agent~$i$ uses these reports to determine cache validity and age, and tracks pending deliveries from its earlier decisions and the known delivery schedule.

  Agent~$i$ broadcasts one control packet containing each peer's vehicle ID and one 16-bit selection mask per task. Each bit identifies one group: 1 instructs that peer to send the group and 0 to skip it. Each peer reads its own masks and broadcasts the selected task information. We count the decision packet once, not once per recipient. The accounting includes packet headers, field descriptions, payloads, and checksums; it excludes radio- layer overhead and retransmissions.

  On the complete official test set, these exchanges raise communication volume from 32.88\% to 33.13\% for \rlname{} and from 26.61\% to 26.85\% for \methodname{}. Thus, controller communication adds about one-quarter of a percentage point in either case, without changing the sharing decisions or predicted paths.

\section{Baseline Adaptations}
\label{app:baselines}

 The four adapted external baselines select detection and segmentation information separately and share all available motion records derived from each method's detections. In the main comparison, all methods use the same frozen trajectory planner, delivery protocol, and ego speed computed from the current and next recorded positions. Independent PPO, by contrast, learns a separate sharing policy for each of the three tasks, including motion (Appendix~\ref{app:joint-independent}). Appendix~\ref{app:causal-speed} compares the methods using speed computed from current and previous positions.
  
CooperTrim~\citep{coopertrim2026} uses temporal uncertainty to request feature channels and receive peer responses. Where2comm~\citep{hu2022where2comm} uses confidence maps and spatial requests. We use a 40\% budget for selecting spatial feature locations, with 20\% of that budget allocated to the initial broadcast and 80\% to request-conditioned replies. Their required selection and fusion components are fitted to the task pipelines. The 40\% budget is not a cap on transmitted bytes: measured volume also counts the request maps and each directed reply, including replies to non-ego receivers.

When2com matches learned query/key descriptions to activate communicating peers and combines their aligned features~\citep{liu2020when2com}. Who2com uses learned handshakes to choose a peer, combining its aligned features with local features~\citep{liu2020who2com}. Their adaptations fine-tune the task networks and communication modules. They share the evaluation planner with the other methods. Query, score, selection, and feature exchanges enter their executed-protocol accounting.

\section{Rule Discovery and Execution}
\label{app:rules}

\subsection{Paired trials and training-scene separation}

After freezing the RL policy, we compare the original selection with an omission action $(d_D,d_S)$, which caps omitted detection and segmentation groups per peer. Tested caps are $(2,1)$, $(3,1)$, $(4,1)$, $(4,2)$, $(5,2)$, and $(6,3)$. An omitted group must already be available at every receiver, with its oldest copy generated at most two frames earlier. A trial preserves the motion selection while recomputing detections, tracks, and motion predictions affected by changed dense messages.

We test all six omission actions at one intervention point in each of 20 training scenes, giving 120 omission trials, each compared with the same policy without omissions. Each scene has a predetermined intervention at frame 25 or 50. The replay state includes recurrent memory, random-number state, queues, caches, trackers, and descriptor history. Restoring that state, a trial applies its omission caps for 16 frames and then follows the frozen policy through frame 84. Full-scene differences in ADE, collision rate, and bytes include the unchanged prefix and all later consequences. Snapshot-versus-full-replay checks establish that the paired comparison starts from the same state.

Four of the 20 training scenes provide examples for proposing rules; the other 16 are used to fit their thresholds. We divide these 16 scenes into five folds, fitting thresholds on four folds and checking them on the remaining fold in turn. We select the rule library using full-scene replays on eight additional training scenes, then freeze it before evaluation on the complete official test set.

\subsection{Conditions, fitting, and composition}

We seek recurring measured conditions under which omissions save bytes with small ADE changes and no observed collision increase. The proposal stage receives all alternatives from its training scenes, including adverse outcomes, with scene measurements and trajectory visualizations. It produces qualitative conditions such as high cache availability or low uncertainty. Numerical fitting determines the thresholds and checks their support. Appendix~\ref{app:rule-prompt} gives the archived prompt and a representative input and output.

A condition is a conjunction of one to three finite interval tests on current measurements or averages of the preceding three completed five-frame summaries. Candidate quantities describe uncertainty, detected objects, received copies, queued deliveries, recent volume, and selected information. Conditions cannot use policy or scene identity, future information, or measured trial outcomes. Missing values produce no match. For each proposed low/high condition, fitting tests the 10th, 25th, 50th, 75th, and 90th percentiles, with the opposite interval endpoint set to the fitting minimum or maximum. Subsets of proposed clauses are considered with each omission cap.

A candidate rule must match at least three training scenes, save bytes in total, and not increase predicted collision rate in any matching scene. When fitting within a fold, we require at least two matching scenes. Both the mean ADE increase and the largest mean obtained by leaving out one matching scene must be at most $\epsilon$. The worst single-scene increase must be at most $\max(0.002,4\epsilon)$\,m. A condition may match at most 80\% of the scenes used to fit its thresholds.
     
We combine rules greedily, favoring greater byte savings for the frozen policy subject to the ADE and overlap limits on held-out training scenes. If several rules match, the one with the greatest fitted mean byte saving takes priority. We estimate these priorities without using the scenes held out in each fold. We use $\epsilon=0.002$\,m and check the combined rules in full-scene replay because skipping one update can change later caches and tracks.
     
\subsection{A fitted rule and a worked example}

One retained condition uses recent queued deliveries. Let $A$ be the active-agent count and $\ell_t$ the queued dense receiver deliveries divided by $6A(A-1)$, clipped to $[0,1]$. The factor six normalizes two dense tasks over three delivery intervals. Let $\bar\ell_t$ average the three preceding completed five-frame summaries. Table~\ref{tab:rules} gives this concrete example. Its scene-level condition is followed by a separate freshness check for every proposed omission.

\begin{table}[h]
  \centering\small
  \caption{Example fitted rule. Low recent pending-message load identifies a recurring opportunity to omit updates; each omitted group must still have a recent copy at every receiver. Bounds are rounded here; execution uses full precision.}
  \label{tab:rules}
  \begin{tabularx}{\linewidth}{lY}
    \toprule
    Field & Value \\
    \midrule
    Condition & $0\leq\bar\ell_t\leq0.07986111$ \\
    Per-peer omission caps & Up to 6 detection and 3 segmentation groups \\
    Per-group eligibility & Every receiver has a copy with source age at most 2 frames \\
     Training scenes matching the rule during cross-validation & 8 of 16 \\
    \bottomrule
  \end{tabularx}
\end{table}

Suppose the policy chooses eight detection and four segmentation groups. If this rule matches and five detection and two segmentation groups satisfy the freshness check, those groups are omitted, leaving three detection and two segmentation groups to send. At the next frame, any copy older than two frames loses eligibility, so the policy-selected group is sent. The rule removes eligible groups from the frozen policy’s selection.

\subsection{Runtime combination with the policy}

At every frame, the policy first selects its groups. Within that selection, eligible groups are ordered by youngest maximum receiver age, then smaller feature change, smaller estimated influence, lower policy score, and finally group index. The index only resolves otherwise exact ties. Influence is the larger of the semantic and geometry estimates. Signed standardized feature change preserves the ordering of raw change magnitudes.

Frames 0--14 accumulate three completed summaries while using the policy unchanged. Rules are checked at frames 15, 20, $\ldots$, 70; a matched cap applies for five frames, with eligibility and ordering recomputed each frame. Frames 75--84 follow the policy while earlier omissions continue to affect received inputs. Insufficient history, missing required measurements, or no rule match leaves the policy selection unchanged. Rules filter detection and segmentation; motion still depends on the resulting detections. The runtime controller performs scalar comparisons and sorts selected groups.

On the complete official test set, update skipping reduces task-message volume from 32.88\% to 26.61\% of all-on communication. This saves 19.10\% of the bytes sent by \rlname{} alone, while ADE increases by 0.69\,mm and predicted trajectory overlap changes from 8.59\% to 8.35\%.

\FloatBarrier
\section{Rule-Proposal Prompt and Examples}
\label{app:rule-prompt}

The proposal call uses paired trials from the frozen \rlname{} policy to suggest conditions under which selected updates can be skipped. Numerical fitting determines the thresholds, and full-scene replay checks the resulting rules. The archived call used \texttt{gpt-6-astra}, high reasoning effort, a 10,000-token completion limit, and no fallback. The request contains a system message and one user message with a JSON text block followed by a PNG evidence image. Text is serialized with sorted JSON keys.

\begin{tcolorbox}[enhanced,breakable,colback=black!2,colframe=black!40,title={Exact user-message instruction fields},fonttitle=\bfseries,fontupper=\small]
\textbf{task}. Propose conditional cross-task communication rules for the frozen policy.

\textbf{context}. Cooperative driving, V2X-Sim, frozen DiscoNet detection/segmentation and CMP motion, frozen ego planner. Detection and segmentation each contain 16 channel groups covering the complete map. Motion communicates full detector-derived object histories, not annotations. Each peer sender broadcasts once. The RL actor first picks its own rates and groups. There is no further RL or neural training.

\textbf{intervention}. RL first chooses rates and groups. A cache-refresh action can omit only selected groups already valid in EVERY active receiver, whose maximum source age is at most two frames. Order eligible groups by youngest worst-receiver age, lowest SIGNED standardized temporal change, lowest maximum first-order influence, lowest original RL utility, then group ID. Action [d,s] caps omissions per sender for detection and segmentation; it does not force a fixed omission count. Cache eligibility is checked on every frame. Motion selection is never directly reduced. Detection changes recompute policy tracks, CMP and planning. Each measured candidate is applied for 16 frames at its recorded start, then original RL runs through frame 84. Deployment will choose rules every five frames from 15 through 70, apply them through frame 74, and use original RL on frames 75..84.

\textbf{features}. Current causal Arm C statistics and averages of three completed five-frame summaries. past3\_ excludes the current frame. weak\_ statistics now concern up to the FIRST THREE cache-eligible groups in the above refresh ordering per sender, not arbitrary low-utility groups. Summaries use conservative extrema across senders. Missing means abstain. weak\_temporal is the maximum ABSOLUTE standardized temporal score, so low values mean closeness to the normalization mean, NOT necessarily low raw temporal change. The omission ranking itself uses the SIGNED score. Utility entropy is not a safety probability. Local first-order influence is a proxy, not an oracle. Cache validity alone does not prove that old information remains accurate. All allowed names are exactly those listed below.

\textbf{delay}. Dense messages arrive at the next frame or one frame later (200 ms/frame, maximum random delay 300 ms), and receiver group caches persist for five frames. Motion uses the original two-frame history delay and TTL5. A reduced transmission first changes a receiver after arrival, then influences later tracking, motion and planning.

\textbf{labels}. All ADE/overlap/trajectory labels are offline training evidence only. Deployment receives only allowed\_features. Numerical fitting uses five folds of training scenes. Each scene is checked using thresholds fitted on the other folds. Separate training scenes then replay repeated rules through complete scenes to test composition. The shown examples are representative evidence, not proof of safety.

\textbf{collection\_schedule}. One predetermined start (frame 25 or 50) per training scene; six omission actions for the frozen policy, with outcomes measured over all 85 frames.
    
\textbf{objective}. Propose rules that reduce communication relative to the frozen policy without update skipping. Aim to save 4 to 5 percentage points of all-on-normalized task-message volume. Fit thresholds and action caps locally. Separate numerical checks allow paired mean ADE increases of 0.0005, 0.001, or 0.002 meters and no collision increase in any audit scene. Do not condition on policy ID, seed, scene, future information, or offline metric outcomes.

\textbf{request}. Return at most 24 complementary hypotheses, each with 1..3 low/high clauses and an action. Prefer interactions of cache state, weak-group influence, uncertainty and temporal stability, including cross-task conditions. Explain why apparently good short-horizon reductions can fail later. Qualitative directions only: numerical thresholds will be fitted locally on separate training scenes. Do not use an unobserved obstacle as a predicate. A lack of detected objects does not establish an empty scene. Return one JSON object with proposals and analysis. Do not output executable code.

\textbf{units}. Uncertainty/confidence/validity/occlusion and selected fractions are normalized. Cache age is divided by TTL+1. Object speed and ego speed use /20 m/s normalization. weak\_temporal is magnitude of standardized temporal change. previous\_volume is last frame's actual serialized bytes / all-on bytes. ADE deltas are meters; overlap deltas are fractions of evaluated trajectory windows, not closed-loop accidents.

\end{tcolorbox}

\begin{tcblisting}{enhanced,breakable,listing only,colback=black!2,colframe=black!40,
title={Exact control fields and requested output structure},fonttitle=\bfseries,
listing options={basicstyle=\ttfamily\scriptsize,breaklines=true,columns=fullflexible,keepspaces=true,showstringspaces=false}}
{
  "actions": [
    [
      2,
      1
    ],
    [
      3,
      1
    ],
    [
      4,
      1
    ],
    [
      4,
      2
    ],
    [
      5,
      2
    ],
    [
      6,
      3
    ]
  ],
  "data_scope": {
    "audit_scene_count": 8,
    "fit_scene_count": 16,
    "folds": 5,
    "proposer_scenes": [
      10,
      61,
      70,
      80
    ]
  },
  "output_format": {
    "analysis": "Evidence and delayed-effect failure analysis",
    "proposals": [
      {
        "action": [
          2,
          1
        ],
        "clauses": [
          {
            "direction": "high",
            "feature": "cache_valid"
          },
          {
            "direction": "low",
            "feature": "det_weak_influence"
          }
        ],
        "rationale": "Hypothesis to be tested"
      }
    ]
  },
  "quality_targets": {
    "additional_volume_reduction_pp": 4.0,
    "paired_ade_increase_m": [
      0.0005,
      0.001,
      0.002
    ]
  }
}
\end{tcblisting}

\begin{tcolorbox}[enhanced,breakable,colback=black!2,colframe=black!40,title={Allowed condition vocabulary},fonttitle=\bfseries,fontupper=\small\raggedright]
\texttt{cache\_age}, \texttt{cache\_valid}, \texttt{det\_selected}, \texttt{det\_utility\_entropy}, \texttt{det\_weak\_cache\_age}, \texttt{det\_weak\_cache\_valid}, \texttt{det\_weak\_influence}, \texttt{det\_weak\_object\_proximity}, \texttt{det\_weak\_temporal}, \texttt{det\_weak\_uncertainty}, \texttt{detection\_uncertainty}, \texttt{ego\_speed}, \texttt{motion\_rate\_entropy}, \texttt{motion\_selected}, \texttt{motion\_utility\_entropy}, \texttt{object\_approach}, \texttt{object\_confidence}, \texttt{object\_speed}, \texttt{occlusion\_risk}, \texttt{past3\_cache\_age}, \texttt{past3\_cache\_valid}, \texttt{past3\_det\_selected}, \texttt{past3\_det\_utility\_entropy}, \texttt{past3\_det\_weak\_cache\_age}, \texttt{past3\_det\_weak\_cache\_valid}, \texttt{past3\_det\_weak\_influence}, \texttt{past3\_det\_weak\_object\_proximity}, \texttt{past3\_det\_weak\_temporal}, \texttt{past3\_det\_weak\_uncertainty}, \texttt{past3\_detection\_uncertainty}, \texttt{past3\_ego\_speed}, \texttt{past3\_motion\_rate\_entropy}, \texttt{past3\_motion\_selected}, \texttt{past3\_motion\_utility\_entropy}, \texttt{past3\_object\_approach}, \texttt{past3\_object\_confidence}, \texttt{past3\_object\_speed}, \texttt{past3\_occlusion\_risk}, \texttt{past3\_pending\_fraction}, \texttt{past3\_previous\_volume}, \texttt{past3\_seg\_selected}, \texttt{past3\_seg\_utility\_entropy}, \texttt{past3\_seg\_weak\_cache\_age}, \texttt{past3\_seg\_weak\_cache\_valid}, \texttt{past3\_seg\_weak\_influence}, \texttt{past3\_seg\_weak\_object\_proximity}, \texttt{past3\_seg\_weak\_temporal}, \texttt{past3\_seg\_weak\_uncertainty}, \texttt{past3\_segmentation\_uncertainty}, \texttt{pending\_fraction}, \texttt{previous\_volume}, \texttt{seg\_selected}, \texttt{seg\_utility\_entropy}, \texttt{seg\_weak\_cache\_age}, \texttt{seg\_weak\_cache\_valid}, \texttt{seg\_weak\_influence}, \texttt{seg\_weak\_object\_proximity}, \texttt{seg\_weak\_temporal}, \texttt{seg\_weak\_uncertainty}, \texttt{segmentation\_uncertainty}.
\end{tcolorbox}

Scene and policy identifiers label offline evidence and are excluded from runtime rule conditions.

\begin{tcblisting}{enhanced,breakable,listing only,colback=black!2,colframe=black!40,
  title={Actual paired-trial input excerpt},fonttitle=\bfseries,
  listing options={basicstyle=\ttfamily\scriptsize,breaklines=true,columns=fullflexible,keepspaces=true,showstringspaces=false}}
  {
    "action": [2, 1],
    "ade_delta": 3.0517578125e-05,
    "bytes_saved": 5373634,
    "overlap_delta": 0.0,
    "policy": "armc_seed7_u60",
    "scene": 10,
    "start": 25,
    "state": {
      "cache_valid": 0.875,
      "det_weak_uncertainty": 0.010857466608285904,
      "past3_pending_fraction": 0.0555555559694767,
      "seg_weak_uncertainty": 0.009729428216814995
    }
  }
  \end{tcblisting}

We next show one qualitative proposal produced before threshold and omission-cap fitting; Table~\ref{tab:rules} reports the deployed fitted rule.

\begin{tcblisting}{enhanced,breakable,listing only,colback=black!2,colframe=black!40,
title={Actual proposal output},fonttitle=\bfseries,
listing options={basicstyle=\ttfamily\scriptsize,breaklines=true,columns=fullflexible,keepspaces=true,showstringspaces=false}}
{
  "action": [
    2,
    1
  ],
  "clauses": [
    {
      "direction": "high",
      "feature": "cache_valid"
    },
    {
      "direction": "low",
      "feature": "det_weak_uncertainty"
    },
    {
      "direction": "low",
      "feature": "seg_weak_uncertainty"
    }
  ],
  "rationale": "Test whether broad cache availability combined with low uncertainty in both omission prefixes identifies useful small reductions. "
}
\end{tcblisting}

%% file: sections/statements.tex
\section{Ethics Statement}
This work investigates communication-efficient cooperative perception for connected autonomous agents. Our experiments use the publicly available V2X-Sim dataset and pretrained perception models, without involving human participants or private personal data. The findings are based on offline evaluation; deployment in safety-critical autonomous systems would require further real-world testing and safety validation.

\section{Reproducibility Statement}
To support reproducibility, we document the dataset, pretrained models, training protocols, hyperparameters, and communication and evaluation settings in Section~\ref{sec:experiment-setup} and Appendices~\ref{app:planner}, \ref{app:policy}, and~\ref{app:protocol}. Rule fitting and the proposal prompt are detailed in Appendices~\ref{app:rules} and~\ref{app:rule-prompt}. All code and trained checkpoints will be released.

%% file: main.bbl
\begin{thebibliography}{36}
\providecommand{\natexlab}[1]{#1}
\providecommand{\url}[1]{\texttt{#1}}
\expandafter\ifx\csname urlstyle\endcsname\relax
  \providecommand{\doi}[1]{doi: #1}\else
  \providecommand{\doi}{doi: \begingroup \urlstyle{rm}\Url}\fi

\bibitem[Chen and Kr{\"a}henb{\"u}hl(2022)]{chen2022lav}
Dian Chen and Philipp Kr{\"a}henb{\"u}hl.
\newblock Learning from all vehicles.
\newblock In \emph{IEEE/CVF Conference on Computer Vision and Pattern Recognition}, pages 17222--17231, 2022.

\bibitem[Chen et~al.(2019)Chen, Ma, Tang, Guo, Yang, and Fu]{chen2019fcooper}
Qi Chen, Xu Ma, Sihai Tang, Jingda Guo, Qing Yang, and Song Fu.
\newblock {F-Cooper}: Feature based cooperative perception for autonomous vehicle edge computing system using {3D} point clouds.
\newblock In \emph{ACM/IEEE Symposium on Edge Computing}, pages 88--100, 2019.

\bibitem[Cho et~al.(2014)Cho, van Merri{\"e}nboer, Gulcehre, Bahdanau, Bougares, Schwenk, and Bengio]{cho2014gru}
Kyunghyun Cho, Bart van Merri{\"e}nboer, Caglar Gulcehre, Dzmitry Bahdanau, Fethi Bougares, Holger Schwenk, and Yoshua Bengio.
\newblock Learning phrase representations using {RNN} encoder-decoder for statistical machine translation.
\newblock In \emph{Conference on Empirical Methods in Natural Language Processing}, 2014.

\bibitem[Cui et~al.(2022)Cui, Qiu, Chen, Stone, and Zhu]{cui2022coopernaut}
Jiaxun Cui, Hang Qiu, Dian Chen, Peter Stone, and Yuke Zhu.
\newblock Coopernaut: End-to-end driving with cooperative perception for networked vehicles.
\newblock In \emph{2022 IEEE/CVF Conference on Computer Vision and Pattern Recognition (CVPR)}, page 17231–17241. IEEE, 2022.

\bibitem[Funk et~al.(2021)Funk, Baumann, Berenz, and Trimpe]{Funk_2021}
Niklas Funk, Dominik Baumann, Vincent Berenz, and Sebastian Trimpe.
\newblock Learning event-triggered control from data through joint optimization.
\newblock \emph{IFAC Journal of Systems and Control}, 16:\penalty0 100144, 2021.

\bibitem[Gao et~al.(2025)Gao, Xu, Li, Wang, Fan, and Tu]{gao2025stamp}
Xiangbo Gao, Runsheng Xu, Jiachen Li, Ziran Wang, Zhiwen Fan, and Zhengzhong Tu.
\newblock Stamp: Scalable task- and model-agnostic collaborative perception.
\newblock In \emph{International Conference on Learning Representations}, pages 54656--54676, 2025.

\bibitem[Gupta et~al.(2026)Gupta, Raj, Nguyen, and Zhou]{gupta2026fasta}
Advait Gupta, Rishie Raj, Dang Nguyen, and Tianyi Zhou.
\newblock Fa{STA}*: Fast-slow toolpath agent with subroutine mining for efficient multi-turn image editing.
\newblock In \emph{The Fourteenth International Conference on Learning Representations}, 2026.

\bibitem[Hausknecht and Stone(2015)]{hausknecht2015drqn}
Matthew Hausknecht and Peter Stone.
\newblock Deep recurrent {Q}-learning for partially observable {MDPs}.
\newblock In \emph{AAAI Fall Symposium Series}, 2015.

\bibitem[Hu et~al.(2022)Hu, Fang, Lei, Zhong, and Chen]{hu2022where2comm}
Yue Hu, Shaoheng Fang, Zixing Lei, Yiqi Zhong, and Siheng Chen.
\newblock Where2comm: Communication-efficient collaborative perception via spatial confidence maps.
\newblock In \emph{Advances in Neural Information Processing Systems}, 2022.

\bibitem[Hu et~al.(2023)Hu, Yang, Chen, Li, Sima, Zhu, Chai, Du, Lin, Wang, Lu, Jia, Liu, Dai, Qiao, and Li]{hu2023uniad}
Yihan Hu, Jiazhi Yang, Li Chen, Keyu Li, Chonghao Sima, Xizhou Zhu, Siqi Chai, Senyao Du, Tianwei Lin, Wenhai Wang, Lewei Lu, Xiaosong Jia, Qiang Liu, Jifeng Dai, Yu Qiao, and Hongyang Li.
\newblock Planning-oriented autonomous driving.
\newblock In \emph{IEEE/CVF Conference on Computer Vision and Pattern Recognition}, 2023.

\bibitem[Hu et~al.(2024)Hu, Peng, Liu, Ge, Liu, and Chen]{hu2024codefilling}
Yue Hu, Juntong Peng, Sifei Liu, Junhao Ge, Si Liu, and Siheng Chen.
\newblock Communication-efficient collaborative perception via information filling with codebook.
\newblock In \emph{IEEE/CVF Conference on Computer Vision and Pattern Recognition}, 2024.

\bibitem[Huang et~al.(2025)Huang, Zhu, Li, Zhao, and Zhang]{huang2025select2drive}
Jiahao Huang, Jianhang Zhu, Rongpeng Li, Zhifeng Zhao, and Honggang Zhang.
\newblock Select2drive: Pragmatic communications for real-time collaborative autonomous driving.
\newblock \emph{arXiv preprint arXiv:2501.12040}, 2025.

\bibitem[Lei et~al.(2022)Lei, Ren, Hu, Zhang, and Chen]{lei2022syncnet}
Zixing Lei, Shunli Ren, Yue Hu, Wenjun Zhang, and Siheng Chen.
\newblock Latency-aware collaborative perception.
\newblock In \emph{European Conference on Computer Vision}, 2022.

\bibitem[Leong et~al.(2020)Leong, Ramaswamy, Quevedo, Karl, and Shi]{leong2020deepreinforcementlearningwireless}
Alex~S. Leong, Arunselvan Ramaswamy, Daniel~E. Quevedo, Holger Karl, and Ling Shi.
\newblock Deep reinforcement learning for wireless sensor scheduling in cyber-physical systems, 2020.

\bibitem[Li et~al.(2021)Li, Ren, Wu, Chen, Feng, and Zhang]{li2021disconet}
Yiming Li, Shunli Ren, Pengxiang Wu, Siheng Chen, Chen Feng, and Wenjun Zhang.
\newblock Learning distilled collaboration graph for multi-agent perception.
\newblock In \emph{Advances in Neural Information Processing Systems}, 2021.

\bibitem[Li et~al.(2022)Li, Ma, An, Wang, Zhong, Chen, and Feng]{li2022v2xsim}
Yiming Li, Dekun Ma, Ziyan An, Zixun Wang, Yiqi Zhong, Siheng Chen, and Chen Feng.
\newblock {V2X-Sim}: Multi-agent collaborative perception dataset and benchmark for autonomous driving.
\newblock \emph{IEEE Robotics and Automation Letters}, 2022.

\bibitem[Liu et~al.(2024)Liu, Hu, Xu, Mao, Ge, Huang, Lu, Xu, Xia, Wang, and Chen]{liu2024codriving}
Genjia Liu, Yue Hu, Chenxin Xu, Weibo Mao, Junhao Ge, Zhengxiang Huang, Yifan Lu, Yinda Xu, Junkai Xia, Yafei Wang, and Siheng Chen.
\newblock Towards collaborative autonomous driving: Simulation platform and end-to-end system.
\newblock \emph{arXiv preprint arXiv:2404.09496}, 2024.

\bibitem[Liu et~al.(2020{\natexlab{a}})Liu, Tian, Glaser, and Kira]{liu2020when2com}
Yen-Cheng Liu, Junjiao Tian, Nathaniel Glaser, and Zsolt Kira.
\newblock When2com: Multi-agent perception via communication graph grouping.
\newblock In \emph{IEEE/CVF Conference on Computer Vision and Pattern Recognition}, 2020{\natexlab{a}}.

\bibitem[Liu et~al.(2020{\natexlab{b}})Liu, Tian, Ma, Glaser, Kuo, and Kira]{liu2020who2com}
Yen-Cheng Liu, Junjiao Tian, Chih-Yao Ma, Nathan Glaser, Chia-Wen Kuo, and Zsolt Kira.
\newblock Who2com: Collaborative perception via learnable handshake communication.
\newblock In \emph{IEEE International Conference on Robotics and Automation}, 2020{\natexlab{b}}.

\bibitem[Molchanov et~al.(2017)Molchanov, Tyree, Karras, Aila, and Kautz]{molchanov2017pruning}
Pavlo Molchanov, Stephen Tyree, Tero Karras, Timo Aila, and Jan Kautz.
\newblock Pruning convolutional neural networks for resource efficient inference.
\newblock In \emph{International Conference on Learning Representations}, 2017.

\bibitem[Mukhopadhyay et~al.(2026)Mukhopadhyay, Roy-Chowdhury, and Qiu]{coopertrim2026}
Shilpa Mukhopadhyay, Amit Roy-Chowdhury, and Hang Qiu.
\newblock {COOPERTRIM}: Adaptive data selection for uncertainty-aware cooperative perception.
\newblock In \emph{International Conference on Learning Representations}, 2026.

\bibitem[Schulman et~al.(2016)Schulman, Moritz, Levine, Jordan, and Abbeel]{schulman2016gae}
John Schulman, Philipp Moritz, Sergey Levine, Michael Jordan, and Pieter Abbeel.
\newblock High-dimensional continuous control using generalized advantage estimation.
\newblock In \emph{International Conference on Learning Representations}, 2016.

\bibitem[Schulman et~al.(2017)Schulman, Wolski, Dhariwal, Radford, and Klimov]{schulman2017ppo}
John Schulman, Filip Wolski, Prafulla Dhariwal, Alec Radford, and Oleg Klimov.
\newblock Proximal policy optimization algorithms.
\newblock \emph{arXiv preprint arXiv:1707.06347}, 2017.

\bibitem[Shinn et~al.(2023)Shinn, Cassano, Berman, Gopinath, Narasimhan, and Yao]{shinn2023reflexion}
Noah Shinn, Federico Cassano, Edward Berman, Ashwin Gopinath, Karthik Narasimhan, and Shunyu Yao.
\newblock Reflexion: Language agents with verbal reinforcement learning.
\newblock \emph{arXiv preprint arXiv:2303.11366}, 2023.

\bibitem[Stooke et~al.(2020)Stooke, Achiam, and Abbeel]{stooke2020pid}
Adam Stooke, Joshua Achiam, and Pieter Abbeel.
\newblock Responsive safety in reinforcement learning by {PID} lagrangian methods.
\newblock In \emph{International Conference on Machine Learning}, 2020.

\bibitem[Wang et~al.(2023{\natexlab{a}})Wang, Zhang, Wang, Zhao, and Zhou]{wang2023core}
Binglu Wang, Lei Zhang, Zhaozhong Wang, Yongqiang Zhao, and Tianfei Zhou.
\newblock Core: Cooperative reconstruction for multi-agent perception.
\newblock In \emph{2023 IEEE/CVF International Conference on Computer Vision (ICCV)}, pages 8676--8686, 2023{\natexlab{a}}.

\bibitem[Wang et~al.(2023{\natexlab{b}})Wang, Xie, Jiang, Mandlekar, Xiao, Zhu, Fan, and Anandkumar]{wang2023voyager}
Guanzhi Wang, Yuqi Xie, Yunfan Jiang, Ajay Mandlekar, Chaowei Xiao, Yuke Zhu, Linxi Fan, and Anima Anandkumar.
\newblock Voyager: An open-ended embodied agent with large language models.
\newblock \emph{arXiv preprint arXiv:2305.16291}, 2023{\natexlab{b}}.

\bibitem[Wang et~al.(2020)Wang, Manivasagam, Liang, Yang, Zeng, and Urtasun]{wang2020v2vnet}
Tsun-Hsuan Wang, Sivabalan Manivasagam, Ming Liang, Bin Yang, Wenyuan Zeng, and Raquel Urtasun.
\newblock V2vnet: Vehicle-to-vehicle communication for joint perception and prediction.
\newblock In \emph{Computer Vision – ECCV 2020: 16th European Conference, Glasgow, UK, August 23–28, 2020, Proceedings, Part II}, page 605–621, Berlin, Heidelberg, 2020. Springer-Verlag.

\bibitem[Wang et~al.(2025)Wang, Wang, Wu, Ma, Li, Qiu, and Li]{wang2025cmp}
Zehao Wang, Yuping Wang, Zhuoyuan Wu, Hengbo Ma, Zhaowei Li, Hang Qiu, and Jiachen Li.
\newblock {CMP}: Cooperative motion prediction with multi-agent communication.
\newblock \emph{IEEE Robotics and Automation Letters}, 2025.

\bibitem[Weng et~al.(2020)Weng, Wang, Held, and Kitani]{weng2020ab3dmot}
Xinshuo Weng, Jianren Wang, David Held, and Kris Kitani.
\newblock {3D} multi-object tracking: A baseline and new evaluation metrics.
\newblock In \emph{IEEE/RSJ International Conference on Intelligent Robots and Systems}, 2020.

\bibitem[Xu et~al.(2022{\natexlab{a}})Xu, Xiang, Tu, Xia, Yang, and Ma]{xu2022v2xvit}
Runsheng Xu, Hao Xiang, Zhengzhong Tu, Xin Xia, Ming-Hsuan Yang, and Jiaqi Ma.
\newblock {V2X-ViT}: Vehicle-to-everything cooperative perception with vision transformer.
\newblock In \emph{European Conference on Computer Vision}, 2022{\natexlab{a}}.

\bibitem[Xu et~al.(2022{\natexlab{b}})Xu, Xiang, Xia, Han, Li, and Ma]{xu2022opv2v}
Runsheng Xu, Hao Xiang, Xin Xia, Xu Han, Jinlong Li, and Jiaqi Ma.
\newblock {OPV2V}: An open benchmark dataset and fusion pipeline for perception with vehicle-to-vehicle communication.
\newblock In \emph{IEEE International Conference on Robotics and Automation}, 2022{\natexlab{b}}.

\bibitem[Xu et~al.(2023)Xu, Tu, Xiang, Shao, Zhou, and Ma]{xu2023cobevt}
Runsheng Xu, Zhengzhong Tu, Hao Xiang, Wei Shao, Bolei Zhou, and Jiaqi Ma.
\newblock {CoBEVT}: Cooperative bird's eye view semantic segmentation with sparse transformers.
\newblock In \emph{Proceedings of the 6th Conference on Robot Learning}, pages 989--1000, 2023.

\bibitem[Yang et~al.(2023)Yang, Yang, Wang, Liu, Xu, Yin, Zhai, and Zhang]{yang2023how2comm}
Dingkang Yang, Kun Yang, Yuzheng Wang, Jing Liu, Zhi Xu, Rongbin Yin, Peng Zhai, and Lihua Zhang.
\newblock How2comm: Communication-efficient and collaboration-pragmatic multi-agent perception.
\newblock In \emph{Advances in Neural Information Processing Systems}, 2023.

\bibitem[Yu et~al.(2024)Yu, Yang, Zhong, Yang, Fan, Luo, and Nie]{yu2024univ2x}
Haibao Yu, Wenxian Yang, Jiaru Zhong, Zhenwei Yang, Siqi Fan, Ping Luo, and Zaiqing Nie.
\newblock End-to-end autonomous driving through {V2X} cooperation.
\newblock \emph{arXiv preprint arXiv:2404.00717}, 2024.

\bibitem[Zhang et~al.(2026)Zhang, Yan, and Li]{zhang2026resco}
Ying Zhang, Leibing Yan, and Guang Li.
\newblock Reinforcement learning-based resource allocation for multi-task multi-codebook semantic communications.
\newblock \emph{Physical Communication}, 75:\penalty0 102982, 2026.

\end{thebibliography}
